\documentclass[10pt,twocolumn,letterpaper]{article}

\usepackage[pagenumbers]{cvpr} 

\makeatletter
\renewcommand{\paragraph}{%
  \@startsection{paragraph}{4}{0pt}%
    {0.5ex}{-1em}{\normalfont\normalsize\bfseries}}
\makeatother

\usepackage{booktabs}
\usepackage{algorithm}
\usepackage[noend]{algpseudocode}
\usepackage{multirow}
\usepackage{graphicx}

\newif\ifshowcomments
\showcommentsfalse
\definecolor{erichcolor}{rgb}{0.0,0.35,0.75}
\definecolor{sebastiancolor}{rgb}{0.85,0.45,0.0}
\definecolor{johannescolor}{rgb}{0.0,0.55,0.25}
\definecolor{lisacolor}{rgb}{0.6,0.15,0.6}

\usepackage{amsmath}
\usepackage{amssymb}
\usepackage{mathtools}
\usepackage{amsthm}
\usepackage{bbm} 

\usepackage{xcolor}
\usepackage{pgfplots}
\pgfplotsset{compat=1.18}
\usepackage{tikz}
\usetikzlibrary{spy, arrows.meta, positioning, calc, fit}
\DeclareRobustCommand{\stg}[1]{\textcircled{\scriptsize\bfseries #1}}

\definecolor{my-black}   {HTML}{000000}
\definecolor{my-white}   {HTML}{ffffff}
\definecolor{my-gray}    {HTML}{7d828c}
\definecolor{my-lg}      {HTML}{bfce52}
\definecolor{my-green}   {HTML}{5ba755}
\definecolor{my-blue}    {HTML}{0084bb}
\definecolor{my-yellow}  {HTML}{f1bc3f}
\definecolor{my-red}     {HTML}{d95c4c}
\definecolor{my-purple}  {HTML}{ae619d}

\usepackage{diagbox}

\tikzset{
    img/.style={inner sep=0,anchor=center},
    mylabel/.style={anchor=north,yshift=.75cm,align=center,text depth=.75cm,font=\small},
}

\theoremstyle{plain}

\theoremstyle{definition}

\theoremstyle{remark}

\usepackage[textsize=tiny]{todonotes}

\newcommand{\bz}{{\boldsymbol z}}
\newcommand{\bx}{{\mathbf x}}

\DeclareMathOperator*{\argmin}{arg\,min} 

\newcommand{\Reg}{\mathcal{R}}
\newcommand{\Den}{\mathrm{D}}
\newcommand{\by}{{\mathbf y}}
\newcommand{\bu}{{\mathbf u}}
\newcommand{\bH}{{\mathbf H}}
\newcommand{\bP}{{\mathbf P}}
\newcommand{\bE}{{\mathbf E}}
\newcommand{\bA}{{\mathbf A}}
\newcommand{\bW}{{\mathbf W}}
\newcommand{\Hess}{\nabla^2}

\makeatletter
\def\suppref@first#1,#2\@nil{#1}
\newcommand{\suppref}[1]{%
  \edef\suppref@lab{\suppref@first#1,\@nil}%
  \cref{#1}}  
\makeatother

\definecolor{cvprblue}{rgb}{0.21,0.49,0.74}
\usepackage[pagebackref,breaklinks,colorlinks,allcolors=cvprblue]{hyperref}

\def\paperID{0} 
\def\confName{CVPR}
\def\confYear{2026}

\title{Variational Imaging with Total Deep Variation: A Foundational Regularizer for Inverse Problems}

\author{Johannes Hertrich$^{1}$\thanks{Equal contribution.} \qquad Erich Kobler$^{2,3}$\footnotemark[1] \qquad Lisa Krimbacher$^{2}$ \qquad Sebastian Neumayer$^{4}$\\[0.5em]
{\small $^1$Institute of Computer Science, University of G\"ottingen, Germany}\\
{\small $^2$Institute for Machine Learning, JKU Linz, Austria}\\
{\small $^3$LIT AI Lab, Department of Virtual Morphology, Clinical Research Institute Medical AI, JKU Linz, Austria}\\
{\small $^4$Faculty of Mathematics, Chemnitz University of Technology, Germany}
}

\begin{document}
\maketitle

\begin{abstract}
Recent reconstruction foundation models such as RAM~\cite{terris2025ram} solve many inverse problems with one feed-forward network, but their objective is implicit and tied to the training operators. Explicit learned regularizers work with any forward model but have lagged behind in performance.
We close this gap by extending total deep variation (TDV) to a noise-conditioned smooth energy model and train it on denoising alone with a bilevel scheme. It can be applied to any inverse problem by plugging in the corresponding data term and fitting two scalar hyperparameters, namely the noise level $\sigma$ and the regularization strength $\lambda$. 
With just 1-2M parameters, it is competitive on image restoration tasks, and clearly outperforms recent plug-and-play and end-to-end models on MRI, CT and non-linear problems.
Moreover, fine-tuning on noisy measurements with a SURE-based loss improves performance further.\footnote{Code and pretrained weights are available at \url{https://github.com/johertrich/Variational_TDV}.}
\end{abstract}

\colorlet{tzRAMdark}{my-gray!80!my-black}
\colorlet{tzRAMlight}{my-gray!55!my-white}
\colorlet{tzMed}{my-yellow!80!my-black}
\colorlet{tzGS}{my-lg!75!my-black}   
\colorlet{tzDP}{my-red}              

\newcommand{\tzpic}[5]{%
  \IfFileExists{figs/teaser/#3.png}%
    {\node[inner sep=0, draw=#4, line width=1pt] at (#1,#2) {\includegraphics[width=#5]{figs/teaser/#3.png}};}%
    {\node[fill=my-gray!12, draw=#4, line width=1pt, minimum size=#5, inner sep=0, font=\tiny, text=my-gray] at (#1,#2) {TODO};}}

\newlength{\tzs}  
\newcommand{\tzsplit}[5]{%
  \IfFileExists{figs/teaser/#3.png}%
    {\node[inner sep=0] at (#1,#2) {\includegraphics[width=\tzs]{figs/teaser/#3.png}};}%
    {\node[fill=my-gray!12, minimum size=\tzs, inner sep=0, anchor=center] at (#1,#2) {};
     \node[font=\tiny, text=my-gray] at (#1-0.27,#2+0.3) {TODO};}
  \begin{scope}
    \clip (#1-0.5,#2-0.5) -- (#1+0.5,#2-0.5) -- (#1+0.5,#2+0.5) -- cycle;
    \IfFileExists{figs/teaser/#4.png}%
      {\node[inner sep=0] at (#1,#2) {\includegraphics[width=\tzs]{figs/teaser/#4.png}};}%
      {\fill[my-gray!35] (#1-0.5,#2-0.5) rectangle (#1+0.5,#2+0.5);
       \node[font=\tiny, text=my-black] at (#1+0.27,#2-0.3) {TODO};}
  \end{scope}
  \draw[#5, line width=0.6pt] (#1-0.5,#2-0.5) -- (#1+0.5,#2+0.5);
  \draw[#5, line width=1.3pt] (#1-0.5,#2-0.5) rectangle (#1+0.5,#2+0.5);}

\newcommand{\tzdot}[4]{%
  \begin{scope}
    \clip (#1) circle (0.1cm);
    \ifnum#2=1 \fill[#4] ($(#1)+(-0.1cm,-0.1cm)$) -- ($(#1)+(-0.1cm,0.1cm)$) -- ($(#1)+(0.1cm,0.1cm)$) -- cycle; \fi
    \ifnum#3=1 \fill[#4] ($(#1)+(-0.1cm,-0.1cm)$) -- ($(#1)+(0.1cm,-0.1cm)$) -- ($(#1)+(0.1cm,0.1cm)$) -- cycle; \fi
  \end{scope}
  \draw[#4, line width=0.5pt] (#1) circle (0.1cm);
  \draw[#4, line width=0.3pt] ($(#1)+(-0.1cm,-0.1cm)$) -- ($(#1)+(0.1cm,0.1cm)$);}

\renewcommand{\topfraction}{0.95}
\begin{figure}[t]
\centering
\includegraphics{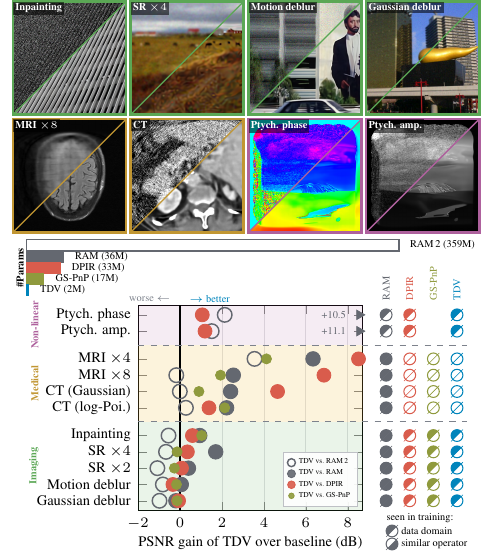}
\caption{Our TDV energy, trained on denoising only, is competitive with end-to-end trained RAM~\cite{terris2025ram} (17$\times$ more parameters) on natural-image problems and clearly surpasses it on non-linear and medical inverse problems.
\emph{Top:} degraded observation (upper left) and TDV reconstruction (lower right).
\emph{Bottom:} PSNR gain of TDV over RAM, RAM\,2~\cite{blurlabs2026ram2} (commercial, for reference only), GS-PnP and DPIR; positive values favor TDV. Circles at right: the upper-left half is filled if the method trained on the task's data domain, the lower-right half if trained on a similar operator.}
\label{fig:teaser}
\end{figure}

\section{Introduction}
\label{sec:intro}

Image reconstruction is the recovery of an unknown image $\bx$ from indirect measurements $\by = N(\bH\bx)$, where the forward operator $\bH$ models the acquisition physics and $N$ the measurement noise.
Instances range from linear operators, such as the subsampled Fourier transform of accelerated MRI~\cite{zbontar2018fastmri}, the Radon transform of CT~\cite{leuschner2021lodopab} and the blur and decimation of deconvolution and super-resolution, to non-linear ones such as the phaseless diffraction measurements of ptychography~\cite{rodenburg2019ptychography}.
These problems are ill-posed, and the variational framework resolves the ambiguity by defining the reconstruction as $\hat{\bx} \in \argmin_{\bx} f(\bH\bx, \by) + \lambda \Reg(\bx)$.
Here, the data term $f$ derives from the noise statistics (a squared $\ell_2$ distance for Gaussian noise, a Kullback--Leibler divergence for Poisson noise), the regularizer $\Reg$ incorporates prior knowledge, which may be general, as the piecewise-constant image model underlying total variation~\cite{rudin1992nonlinear}, or domain specific, as a prior learned from MRI or CT images, and $\lambda>0$ balances the two.
This formulation confines the acquisition physics to $f$, leaving a single prior that applies to every operator. It characterizes the reconstruction as a stationary point of an explicit functional whose optimality can be verified a posteriori.

Reconstruction foundation models depart from this paradigm.
RAM~\cite{terris2025ram} and its successor RAM\,2~\cite{blurlabs2026ram2} amortize reconstruction into a single feed-forward network that is trained jointly across a family of operators (e.g.~deblurring, inpainting, super-resolution, MRI or CT).
Inference then reduces to one forward pass, but the objective being solved remains implicit: it admits no inspection, consistency with $\bH$ is not guaranteed, and the admissible operators are determined by the training distribution.
Learned regularizers, from Fields of Experts~\cite{roth2009fields} to adversarial~\cite{lunz2018adversarial} and weakly convex ridge regularizers~\cite{goujon2024learning}, retain the explicit objective and apply to arbitrary operators.
Yet they are typically trained for a single task and noise level and have not attained the performance of end-to-end networks~\cite{hertrich2025learning}.

Can we match foundation models by learning a regularizer $\Reg$?
We extend total deep variation (TDV)~\cite{kobler2020total,kobler2022total} to a noise-conditioned energy $\Reg(\bx,\sigma)$ that is smooth and yields exact gradients and Hessian-vector products.
We propose a modernized three-stage training paradigm that learns a general-purpose regularizer from denoising alone ($\bH=\mathrm{Id}$). It consists of score-based pretraining, bilevel adaptation of the noise conditioner, and full bilevel optimization. Throughout training, we penalize the Hessian norm of the regularizer to control the curvature of the reconstruction objective.
Once the regularizer is trained, it can be applied to any inverse problem without retraining by plugging the forward operator $\bH$ into the data term.
The resulting energy is minimized with off-the-shelf solvers such as nmAPG~\cite{li2015accelerated} or L-BFGS~\cite{liu1989limited}, and only two scalar hyperparameters are adapted per problem, the noise level $\sigma$ and the weight $\lambda$ using a handful of validation images.
With 1--2M parameters ($17\times$ fewer than RAM), our TDV variant remains competitive on RAM's training tasks, such as deblurring and inpainting, and outperforms it on unseen tasks such as multi-coil MRI, CT, and nonlinear ptychography (\cref{fig:teaser}).
In summary, our contributions are:
\begin{itemize}[noitemsep]
\item A noise-conditioned TDV energy $\Reg(\bx,\sigma)$ that admits exact gradients and Hessian-vector products (\cref{sec:arch}).
\item A three-stage training recipe unifying score matching, curvature control and bilevel learning  (\cref{sec:training}).
\item Two reconstruction modes, explicit energy minimization (TDV) and a gradient-step variant (GS-TDV), both solved with generic, problem-independent solvers (\cref{sec:application}).
\item Two levels of task adaptation: calibration of $\sigma$ and $\lambda$ on a few validation images without weight update, and self-supervised fine-tuning with a SURE-based loss.
\item An extensive evaluation on linear and non-linear problems against RAM and plug-and-play baselines, including CT, multi-coil MRI and ptychography (\cref{sec:experiments}).
\end{itemize}

\section{Related Work}
\label{sec:related}

\paragraph{Learned variational regularizers.}
Variational methods~\cite{rudin1992nonlinear} pair a data term with a regularizer, which keeps the prior separate from the forward model and makes the reconstruction a (local) minimizer of a known objective.
Early learned energies use filter banks and potentials~\cite{roth2009fields}; total deep variation (TDV)~\cite{kobler2020total,kobler2022total} replaces the filters with a multiscale network, gaining expressivity at the price of nonconvexity.
Others enforce structure for provable convergence: adversarial regularizers~\cite{lunz2018adversarial}, input-convex networks~\cite{amos2017input} and weakly convex ridge regularizers~\cite{goujon2024learning}.
Benchmarking these families, \citet{hertrich2025learning} find that none reaches end-to-end accuracy, with TDV performing best among them.
All are trained for one task and one noise level.
We adopt TDV, condition it on $\sigma$, control its curvature, and reuse it for any operator by tuning two scalars.

\paragraph{Plug-and-play and gradient-step denoisers.}
Plug-and-play (PnP) methods insert an off-the-shelf denoiser~$\Den_\sigma$ into a proximal splitting scheme~\cite{zhang2022plug,zhu2023denoising}.
Such a denoiser is neither a proximal map nor a gradient, so the iteration minimizes no energy and needs extra assumptions to converge.
Gradient-step denoisers~\cite{hurault2022gradient} instead set $\Den_\sigma=\mathrm{Id}-\nabla\Reg$ for a scalar potential $\Reg$, restoring an explicit objective; a contractive $\nabla\Reg$ makes $\Den_\sigma$ proximal to a weakly convex function~\cite{hurault2022proximal}.
Our regularizer is such a denoiser by construction, but we treat curvature as a training target: a loss on $\|\Hess\Reg\|$ favors the lower-level problem to be strongly convex and the hypergradient systems well conditioned.

\paragraph{Bilevel learning and unrolling.}
Learning a regularizer is naturally bilevel: the upper-level loss is evaluated at the minimizer of the lower-level energy~\cite{kunisch2013bilevel}, extended to nonsmooth lower levels~\cite{ochs2016techniques} and distributed regularization parameters~\cite{hintermueller2022dualization}.
Hypergradients follow from the implicit function theorem and need Hessian solves~\cite{hertrich2025learning}, whose conditioning is governed by the curvature bound above; Jacobian-free backpropagation (JFB)~\cite{fung2022jfb} avoids them at the cost of an inexact gradient.
Unrolling~\cite{gregor2010learning,monga2021algorithm} instead truncates the forward solver and trains through it, as in variational networks~\cite{kobler2017variational,hammernik2018learning} and learned primal-dual reconstruction~\cite{adler2018learned}.
We combine the effectiveness of gradient-step denoisers and bilevel learning in a training recipe.

\paragraph{Reconstruction foundation models.}
RAM~\cite{terris2025ram} augments a DRUNet backbone with Krylov-subspace modules, operator conditioning and bias-free noise conditioning, trained supervised across deblurring, inpainting, super-resolution, MRI and CT.
RAM\,2~\cite{blurlabs2026ram2} scales this to $359$M parameters and adds adaptors that estimate unknown noise and blur from the measurement; it is a commercial product, so hardly any information about its training is available.
All-in-one networks~\cite{potlapalli2023promptir} condition on a degradation type rather than the operator.
Fast as they are, such models expose no objective, guarantee no consistency with $\bH$, and utilize many operator families at training time.

\paragraph{Generative priors.}
Diffusion or flow models can act as priors by guiding the sampling with the data term~\cite{chung2023diffusion,mardani2024variational}, by learning a task-specific correction~\cite{denker2024deft}, or by amortizing the posterior~\cite{spagnoletti2026bam}.
Our first training stage resembles denoising score matching~\cite{vincent2011connection} from diffusion models. However, unlike diffusion models, we keep the noise level fixed at inference and optimize the objective until convergence.

\paragraph{Self-supervised adaptation and SURE.}
Stein's unbiased risk estimate~\cite{stein1981estimation} estimates the error without ground truth and can be used for training~\cite{metzler2018unsupervised} or fine-tuning~\cite{terris2025ram}.
UNSURE~\cite{tachella2025unsure} removes the need to know the noise level and equivariant imaging~\cite{chen2021equivariant} recovers null-space information.

\section{Learning a True Variational Regularizer}
\label{sec:method}
A regularizer that should transfer to any unseen inverse problem cannot depend on a particular forward operator.
We therefore learn it on denoising, and ask three things of it:
state-of-the-art expressive power, exact gradients and Hessian-vector products to apply classical solvers, and a well-behaved curvature such that its minimizers are stable.

\subsection{Noise-Conditioned TDV Energy}
\label{sec:arch}
We build on TDV~\cite{kobler2020total,kobler2022total}, whose multi-scale features effectively model image statistics, and condition it on the noise level $\sigma$ such that one energy serves all noise levels:
\begin{equation}
\Reg(\bx,\sigma)=\frac1C\sum_{c,p}\alpha_c(\sigma)\psi\big([\Psi_\sigma(\bW s(\sigma)\bx)]_{c,p}\big),
\end{equation}
with $C=32$ channels, pixels $p$, and convolution operator $\bW$.
The potential $\psi(z)=\log\cosh z$ is smooth and nonnegative, so $\Reg\ge0$ is bounded from below.
It grows quadratically near zero and linearly for large arguments, which helps to avoid over-smoothing.
The nonlinear filter response processing module $\Psi_\sigma$ stacks $3$ U-Net-type blocks each with $3$ or $4$ scales: coarse scales give a large receptive field, and residual bias- and normalization-free Swish blocks keep the network smooth.
A single conditioner (Fourier features of $\log\sigma$ and an MLP) predict the gains of every micro-block, the weights $\alpha_c$ and the input scale $s$.
Since every component is smooth, $\nabla\Reg$ and Hessian-vector products can be computed efficiently.
Further details are in \suppref{sec:suppl_architecture}.

\subsection{Training Recipe}
\label{sec:training}
We train on denoising, which requires only clean images and keeps $\Reg$ independent of the forward operator $\bH$.
We draw the noise level $\sigma$ uniformly from $[1,30]/255$ (gray) or $[1,40]/255$ (color) and work with random crops from the DRUNET~\cite{zhang2022plug} dataset.
With $\bH=\mathrm{Id}$ and $\lambda=1$, the denoising objective reads
\begin{equation}\label{eq:lower_level}
\bx^\star_\theta(\by,\sigma)\in\argmin_{\bu}\ \tfrac12\|\bu-\by\|_2^2+\Reg_\theta(\bu,\sigma).
\end{equation}
Solving it in every training step is expensive, so we begin cheaply and move gradually toward the full problem in three stages (hyperparameters in \suppref{sec:suppl_training}).

\paragraph{\stg{1} Hessian-regularized pretraining.}
We first train the gradient-step denoiser $\Den_\sigma(\by)=\by-\nabla\Reg(\by,\sigma)$ via:
\begin{equation} \label{eq:pretraining}
\min_\theta\ \mathbb E\big[\ell(\Den_\sigma(\by),\bx)+\gamma\max(\|\Hess\Reg(\tilde\bx,\sigma)\|^2,0.9)\big]+\mu \mathcal C(\theta),
\end{equation}
with $\tilde\bx$ uniform on the line joining $\by$ and $\Den_\sigma(\by)$, a scaled MSE loss $\ell$ (plus LPIPS~\cite{zhang2018unreasonable} for color), and the spectral norm estimated by power iterations.
This involves only one gradient evaluation instead of a minimization.
The MSE term fits $\nabla\Reg$ to $-\sigma^2$ times the score of the $\sigma$-smoothed data density~\cite{vincent2011connection}.
A pure score fit leaves the curvature uncontrolled, although solvers and hypergradients rely on it.
If $\|\Hess\Reg\|\le L_\Reg<1$, the lower-level problem \eqref{eq:lower_level} is $(1-L_\Reg)$-strongly convex and $(1+L_\Reg)$-smooth, so $\bx^\star_\theta$ is unique and the hypergradient linear systems, with matrix $\mathrm{Id}+\Hess\Reg_\theta(\bx^\star_\theta,\sigma)$, have condition number at most $(1+L_\Reg)/(1-L_\Reg)$.
In addition, $\Den_\sigma$ is the proximal operator of a weakly convex function~\cite{hurault2022proximal}.
The second term of \eqref{eq:pretraining} softly promotes $L_\Reg\approx0.95$, where the hinge becomes active.
As power iterations are costly, it is applied only sparsely during pretraining and at every step of the final $2$k training steps.
Finally, $\mathcal C$ penalizes the second derivative of the conditioner's features in $\log\sigma$, promoting smoothness in $\sigma$.

\paragraph{\stg{2} Conditioner fitting.}
Stage~\stg{1} optimizes a single gradient step, but at test time we minimize the energy.
We therefore evaluate the loss on the solution $\bx^\star_\theta$ of \eqref{eq:lower_level} computed with nmAPG~\cite{li2015accelerated}:
\begin{equation}\label{eq:TrainBilevel}
\min_{\theta'}\ \mathbb E\big[\ell(\bx^\star_\theta,\bx)+\gamma'\|\Hess\Reg(\tilde\bx,\sigma)\|^2\big]+\mu \mathcal C(\theta),
\end{equation}
with $\tilde\bx$ now uniform on the segment between $\by$ and $\bx^\star_\theta$, and first adapt only the conditioner ($\theta'\subset\theta$, $1.4$k steps).
These few parameters absorb the one-step-to-minimizer mismatch at every $\sigma$ and give Stage~\stg{3} a good starting point.

\paragraph{\stg{3} Full bilevel learning.}
Finally, we solve \eqref{eq:TrainBilevel} with $\theta'=\theta$ ($15$k steps), optimizing all weights for the quantity used at test time, namely the minimizer.
In both bilevel stages, hypergradients are computed with the implicit function theorem~\cite{hertrich2025learning}.
Both penalties stay active to keep the minimizers in the regime where nmAPG converges and the hypergradient solves are well conditioned.
The linear systems of the implicit function theorem are solved matrix-free with MINRES~\cite{paige1975solution} on Hessian-vector products of the damped lower-level energy (solver settings in \suppref{sec:suppl_training}).

\section{Applying TDV to Inverse Problems}
\label{sec:application}

From the training phase, we obtain weights for noise-conditioned regularizers $\Reg(\bx,\sigma)$. We now use these regularizers to solve general inverse problems of the form $\by=N(\bH\bx)$, with a possibly nonlinear forward operator $\bH$ and a noise process $N$.

\subsection{Reconstruction with TDV}

To reconstruct $\bx$ from $\by=N(\bH\bx)$, we consider a variational problem of the form
\begin{equation}\label{eq:var_prob}
\argmin_{\bx}\ \left\{E(\bx) \coloneqq f(\bH\bx,\by)+\lambda\,\Reg(\bx,\sigma)\right\},
\end{equation}
where $f$ measures the data fit and $\lambda$ and $\sigma$ control the regularization strength. In a Bayesian setting, $f$ is derived from the negative log-likelihood of $\by$ given $\bH\bx$. Examples include $f(\by_1,\by_2)=\|\by_1-\by_2\|^2$ for iid Gaussian noise and $f(\by_1,\by_2)=\mathrm{KL}(\by_2,\by_1)$ for Poisson noise. Using this formulation, we propose the following reconstruction modes.

\paragraph{Mode 1: Explicit Energy Minimization with TDV.}
The first mode defines the reconstruction $\hat\bx$ directly as the minimizer of the variational problem \eqref{eq:var_prob}, using the TDV regularizer with the weights from Stage \stg{3}. We refer to this mode as TDV reconstruction.

\paragraph{Mode 2: Gradient Step Denoisers with GS-TDV.}
As an alternative reconstruction mode, we propose to adapt the gradient step denoising scheme from \cite{hurault2022gradient} using the following two-step procedure.
\begin{enumerate}[noitemsep]
\item Compute the minimizer $\bz$ of \eqref{eq:var_prob} using the denoising weights from Stage \stg{1} and noise level $\sigma_1$.
\item Set $\hat\bx = \Den_{\sigma_2}(\bz)=\bz-\nabla\Reg(\bz,\sigma_2)$.
\end{enumerate}
The final denoising step is motivated by the Bayesian interpretation, in which the regularizer from Stage \stg{1} corresponds by Tweedie's formula to a noisy prior distribution. In contrast to \cite{hurault2022gradient}, we do not require the noise levels $\sigma_1$ and $\sigma_2$ in the two steps to be equal, but treat them as separate hyperparameters. We refer to this mode as GS-TDV reconstruction.

\paragraph{Optimization.} For both reconstruction modes, we numerically solve the variational problem \eqref{eq:var_prob}. 
Depending on the problem, we use gradients of the full objective or exploit the proximal map of the data term. We compare solver choices and runtimes in the ablation study in \cref{sec:ablation} and provide implementation details in \suppref{sec:suppl_optimization}.


\subsection{Supervised Tuning of $\sigma$ and $\lambda$}

The optimal choice of the parameters $(\sigma,\lambda)$ for TDV (or $(\sigma_1,\sigma_2,\lambda)$ for GS-TDV) depends on the precise problem setup, particularly the measurement noise level and the conditioning of the forward operator.
We establish an automated tuning procedure, which we apply to all examples in our numerical experiments.
To this end, we assume access to a validation set of paired data $(\bx_i,\by_i)_{i=1}^N$ for a small number $N$ of samples.
In our experiments, $N$ ranges from $2$ to $14$.
We choose the parameters by maximizing the average PSNR on this validation set using a multiplicative compass search.
For GS-TDV, $\sigma_2$ can be tuned efficiently for each fixed choice of $(\sigma_1,\lambda)$, since it affects only the final denoising step and does not require solving \eqref{eq:var_prob} again.

\subsection{Self-supervised Fine-tuning with SURE}
In some applications, getting paired data is hardly possible.
For a linear forward operator $\bH$ and additive white Gaussian noise with known standard deviation $\sigma$, we can instead fine-tune the weights $\theta$ of the regularizer on the measurements alone with Stein's unbiased risk estimator (SURE) \cite{stein1981estimation}.
Let $\hat\bx_\theta(\by)$ denote the reconstruction from $\by$, i.e., the minimizer of \eqref{eq:var_prob} for TDV and the output after the final denoising step for GS-TDV.
Under the usual regularity assumptions, the SURE loss for a single observation $\by$ is given by
\begin{equation}\label{eq:sure_loss}
\mathrm{SURE}(\theta)=\|\bH\hat\bx_\theta(\by)-\by\|^2+2\sigma^2\mathrm{div}_\by(\bH\hat\bx_\theta(\by)).
\end{equation}
Its expectation equals up to an additive constant the expected data consistency loss $\|\bH\bx-\bH\hat\bx_\theta(\by)\|^2$, so SURE is blind to errors in the null space of $\bH$.
We approximate the divergence by the finite-difference Monte Carlo estimator
$
\mathrm{div}_\by(\bH\hat\bx_\theta(\by))
\approx\frac{1}{\tau}\epsilon^\top\bigl(\bH\hat\bx_\theta(\by+\tau\epsilon)-\bH\hat\bx_\theta(\by)\bigr),
$
with a Rademacher probe $\epsilon\in\{-1,1\}^m$ and small $\tau>0$, where $m$ is the number of noisy measurement entries.
Fine-tuning minimizes \eqref{eq:sure_loss} over all weights on the noisy measurements. This is the bilevel problem of Stage \stg{3}, where the denoising lower-level problem \eqref{eq:lower_level} is replaced by the operator-specific problem \eqref{eq:var_prob} and the upper-level $L^2$-loss by SURE.
We use JFB~\cite{fung2022jfb} for fast gradient computation.
Note that the SURE loss can in principle be also used to calibrate $(\sigma,\lambda)$.

\section{Experiments}
\label{sec:experiments}

We train and evaluate color and grayscale TDV networks with $3$ or $4$ scales on denoising only (\cref{sec:training}; \suppref{tab:model_parameters}); the grayscale networks serve MRI and CT.
We evaluate both reconstruction modes TDV and GS-TDV.
The evaluation is done without updating any weight except for the SURE fine-tuning experiments.

\paragraph{Tasks and data.}
The linear problems comprise Gaussian and motion deblurring at three difficulty levels~\cite{terris2025ram}, inpainting and SR ($\times2$, $\times4$) on LSDIR~\cite{li2023lsdir}, BSD68 or CBSD68~\cite{martin2001database} and Urban100~\cite{huang2015single}, multi-coil MRI ($\times4$, $\times8$) on fastMRI~\cite{zbontar2018fastmri}, and CT ($60$, $128$ views) on LoDoPaB~\cite{leuschner2021lodopab}.

\paragraph{Baselines and calibration.}
We compare with the recent end-to-end models RAM~\cite{terris2025ram} and RAM\,2~\cite{blurlabs2026ram2} and with the plug-and-play methods DPIR~\cite{zhang2022plug}, GS-PnP~\cite{hurault2022gradient} and DiffPIR~\cite{zhu2023denoising}, using their public weights and the DeepInverse framework \cite{tachella2025deepinverse}. RAM\,2 is a commercial model for which only the weights are available, without a detailed description of its training. We therefore include it for illustrative purposes only and exclude it from the comparisons, since it is unclear whether some of the test images were part of its training data.
The hyperparameters of every method are calibrated per task on a small validation split (2--14 images) by maximizing the validation PSNR.

We report PSNR, SSIM and LPIPS; splits, settings and calibrated parameters are detailed in \suppref{sec:suppl_experiments}.

\subsection{Image Restoration Problems}
\label{sec:recon_quality}

\begin{table*}[t]
\centering

\begin{minipage}[t]{0.607\textwidth}
  \vspace{0pt}
\caption{Color results on linear inverse problems. Mean PSNR (dB) and LPIPS over LSDIR, CBSD68 and Urban100, and over the three difficulty levels for deblurring. Best values are \textbf{bolded} and second-best are \underline{underlined}.}
  \label{tab:main_color}
  \footnotesize
  \setlength{\tabcolsep}{2pt}
    \begin{tabular}{l|cc|cc|cc|cc|cc}
\toprule
 & \multicolumn{2}{c}{Gaussian} & \multicolumn{2}{c}{Motion} & \multicolumn{2}{c}{Inpainting} & \multicolumn{2}{c}{SR $\times2$} & \multicolumn{2}{c}{SR $\times4$} \\
\cmidrule(lr){2-3} \cmidrule(lr){4-5} \cmidrule(lr){6-7} \cmidrule(lr){8-9} \cmidrule(lr){10-11}
Model & PSNR & LPIPS & PSNR & LPIPS & PSNR & LPIPS & PSNR & LPIPS & PSNR & LPIPS  \\
\midrule
TDV$\times3$ & 26.21 & .357 & 28.75 & .215 & \underline{29.18} & \underline{.096} & 24.00 & .483 & 21.38 & .650  \\
TDV$\times4$ & 26.18 & .366 & 28.79 & .219 & \textbf{29.23} & \textbf{.094} & 24.07 & .478 & \underline{21.46} & .627  \\
GS-TDV$\times3$ & \underline{26.47} & .323 & 28.88 & \underline{.153} & 28.81 & .100 & 24.23 & .419 & 21.41 & \underline{.618}  \\
GS-TDV$\times4$ & \textbf{26.50} & \underline{.322} & \underline{29.04} & \textbf{.150} & 28.80 & .097 & \textbf{24.28} & \underline{.410} & 21.43 & .633  \\
RAM$^+$ & 26.42 & \textbf{.279} & 28.69 & \textbf{.150} & 28.24 & .144 & 23.60 & .441 & 19.68 & .890  \\
GS-PnP & 26.35 & .328 & 28.92 & .190 & 28.15 & .174 & \underline{24.27} & \textbf{.395} & \textbf{21.52} & \textbf{.598}  \\
DPIR & 26.28 & .357 & \textbf{29.09} & .195 & 28.59 & .121 & 23.93 & .441 & 21.03 & .671  \\
DiffPIR & 26.16 & .330 & 28.48 & .173 & 28.38 & .103 & 24.04 & .423 & 21.27 & .621  \\
\midrule
RAM\,2$^{\ast,+}$ & 27.20 & .250 & 29.56 & .143 & 29.73 & .094 & 25.08 & .312 & 22.06 & .478  \\
\bottomrule
\end{tabular}%
  \\[2pt]\begin{minipage}{\textwidth}\scriptsize $^\ast$No training details of RAM\,2 are available, so it may have been partially trained on these test sets.\\
$^+$RAM and RAM2 have been trained on the evaluated forward operators\end{minipage}
\end{minipage}\hfill%
\begin{minipage}[t]{0.381\textwidth}
  \vspace{0pt}
  \caption{Reconstruction runtime (mean $\pm$ standard deviation in seconds per image; medium deblurring level) on Urban100 ($\approx 1024\times1024$, grayscale networks) on a single NVIDIA A100 GPU. Fastest runtimes are \textbf{bolded} and second-fastest are \underline{underlined}.}
    \label{tab:runtime_main}
  \footnotesize
  \setlength{\tabcolsep}{2pt}
\begin{tabular}{l|cccc}
\toprule
Model & Gaussian & Motion & Inpaint. & SR $\times2$ \\
\midrule
TDV$\times3$ & $14.7{\scriptstyle \pm 4.4}$ & $14.2{\scriptstyle \pm 4.2}$ & $19.3{\scriptstyle \pm 11.5}$ & $25.2{\scriptstyle \pm 11.2}$ \\
TDV$\times4$ & $25.7{\scriptstyle \pm 8.3}$ & $18.0{\scriptstyle \pm 7.0}$ & $21.4{\scriptstyle \pm 10.4}$ & $63.7{\scriptstyle \pm 44.7}$ \\
GS-TDV$\times3$ & \underline{$2.0{\scriptstyle \pm .7}$} & \underline{$1.6{\scriptstyle \pm 1.2}$} & $6.0{\scriptstyle \pm 3.1}$ & \underline{$2.9{\scriptstyle \pm 1.1}$} \\
GS-TDV$\times4$ & $5.1{\scriptstyle \pm 14.4}$ & $1.8{\scriptstyle \pm 1.1}$ & $6.5{\scriptstyle \pm 3.6}$ & $4.0{\scriptstyle \pm 2.3}$ \\
RAM & $\mathbf{.55}{\scriptstyle \pm .08}$ & $\mathbf{.55}{\scriptstyle \pm .08}$ & $\mathbf{.56}{\scriptstyle \pm .10}$ & $\mathbf{.61}{\scriptstyle \pm .09}$ \\
GS-PnP & $8.6{\scriptstyle \pm 3.4}$ & $12.7{\scriptstyle \pm 5.1}$ & $48.2{\scriptstyle \pm 29.5}$ & $13.1{\scriptstyle \pm 6.2}$ \\
DPIR & $3.5{\scriptstyle \pm .7}$ & $3.5{\scriptstyle \pm .7}$ & \underline{$3.5{\scriptstyle \pm .7}$} & $3.5{\scriptstyle \pm .7}$ \\
DiffPIR & $166{\scriptstyle \pm 17}$ & $166{\scriptstyle \pm 17}$ & $165{\scriptstyle \pm 17}$ & $166{\scriptstyle \pm 17}$ \\
\midrule
RAM\,2$^\ast$ & $.70{\scriptstyle \pm .10}$ & $.72{\scriptstyle \pm .11}$ & $.69{\scriptstyle \pm .10}$ & $.72{\scriptstyle \pm .10}$ \\
\bottomrule
\end{tabular}%
\end{minipage}
\end{table*}

\Cref{tab:main_color} summarizes the results for color image restoration tasks.
RAM was trained on these problems and is the main end-to-end competitor.
Grayscale and per dataset as well as difficulty level results are in \suppref{tab:color_all,tab:gray_all}.

With only $2$M parameters ($17\times$ fewer than RAM), the best TDV variant outperforms RAM in PSNR in all three problem classes and obtains the best or second-best scores.

\paragraph{Deblurring.}
GS-TDV$\times4$ is on par with the best baselines in PSNR, RAM for Gaussian blur ($+0.1$\,dB) and DPIR for motion blur ($-0.05$\,dB), while RAM has the lower LPIPS for Gaussian blur ($0.28$ versus $0.32$). The final denoising step of GS-TDV lowers the LPIPS compared to TDV.

\paragraph{Inpainting.}
The explicit energy is strongest here: TDV$\times4$ exceeds the best baselines in terms of PSNR (DPIR, by $0.6$\,dB) and LPIPS (DiffPIR, by $0.01$). It is $0.4$\,dB above GS-TDV, presumably since it uses an order of magnitude more iterations to reach convergence.

\paragraph{Super-resolution.}
GS-PnP is the strongest baseline: GS-TDV$\times4$ matches it for $\times2$ ($24.3$\,dB) and is within $0.1$\,dB of it for $\times4$ ($21.4$ versus $21.5$\,dB).
Qualitative results for inpainting and $\times4$ super-resolution are shown in the top rows of \cref{fig:qual_main}; examples for all tasks are in \suppref{sec:suppl_qualitative}.

\paragraph{Runtime.}
We list average runtimes for the medium deblurring, inpainting, and SR $\times2$ grayscale tasks in \cref{tab:runtime_main}.
For all tasks, RAM runs in under a second.
GS-TDV takes $1.6$-$6.5$\,s, comparable to DPIR and faster than GS-PnP, while the explicit TDV mode is significantly slower ($15$-$64$\,s) since it requires more iterations to converge.

\subsection{Medical Image Reconstruction Problems}
\label{sec:medical}
\begin{figure*}[t]
\centering
\includegraphics{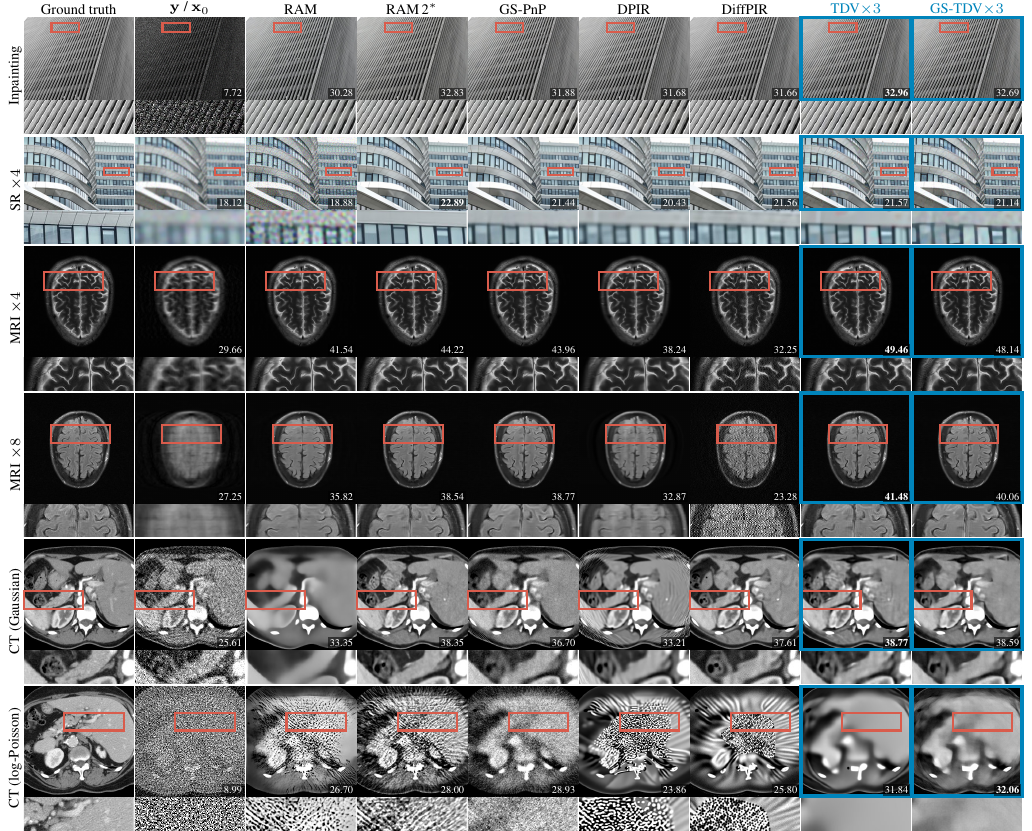}
\caption{Qualitative results on linear inverse problems. PSNR (dB) in the lower right corner of each image, best value in bold; our methods are framed in blue; the region in the red box is enlarged below each image. Top to bottom: inpainting (missing pixels in black) and $\times4$ super-resolution of an Urban100 image, multi-coil MRI with $\times4$ and $\times8$ acceleration (magnitude image), and CT with Gaussian and log-Poisson noise (liver window), where MRI and CT are zero-shot. The second column shows the degraded input $\by$ for inpainting and super-resolution, and the initial reconstruction $\bx_0=\argmin_{\bx}\|\bH\bx-\by\|_2^2$ for MRI and CT (for MRI with an additional $\|\nabla\bx\|_2^2$ term).}
\label{fig:qual_main}
\end{figure*}

We apply the models trained on natural images zero-shot to multi-coil magnetic resonance imaging (MRI) and computed tomography (CT) in \cref{tab:mcmri_ct_ood_benchmarks}, using the grayscale TDV variants.
Since the energy is independent of the forward operator, only the data term changes, whereas RAM was explicitly trained on these domains and operators (fastMRI brain and LIDC-IDRI, the original source of LoDoPaB).
Qualitative results are shown in the lower rows of \cref{fig:qual_main}.

\paragraph{MRI.}
Since the MRI images are complex-valued and TDV is a real-valued model, we apply it independently to the real and imaginary parts, i.e., the regularizer is the sum of the TDV energies of both parts.
The TDV variants outperform all baselines, with PSNR gains over RAM of $6.4$\,dB ($\times4$) and $2.8$\,dB ($\times8$), GS-PnP and DPIR trail the best TDV variant by $2.2$--$8.6$\,dB.
For $\times4$ acceleration, the explicit TDV models are $1.6$--$1.7$\,dB better than their GS-TDV counterparts, while for the more ill-posed $\times8$ acceleration the gradient-step variants GS-TDV are ahead by $0.3$--$0.5$\,dB.
The SSIM shows the same ordering.

\paragraph{CT.}
We consider two noise models: Gaussian noise with $60$ views, and log-Poisson noise with $128$ views, which models the photon counting statistics of low-dose CT and is thus the more realistic setting.
For the log-Poisson noise, we only replace the quadratic data term by the log-Poisson likelihood and keep the regularizer unchanged, highlighting that TDV handles different noise types without any retraining.
TDV$\times3$ and TDV$\times4$ exceed RAM by $2.4$\,dB with Gaussian noise, and GS-TDV$\times4$ exceeds RAM by $2.2$\,dB with log-Poisson noise.

\paragraph{Summary.}
TDV outperforms RAM on all considered medical problems, although TDV was only trained on natural-image denoising, whereas RAM (and presumably RAM\,2) was trained on these domains and operators.

\newlength{\mqtw}\newlength{\mqtwmax}
\definecolor{psnrfg}{HTML}{FFFFFF}
\definecolor{psnrbg}{HTML}{000000}
\tikzset{psnrlabel/.style={inner sep=1pt, font=\tiny, text=psnrfg, fill=psnrbg, fill opacity=0.55, text opacity=1}}

\newlength{\mqtwb}
\definecolor{psnrfg}{HTML}{FFFFFF}
\definecolor{psnrbg}{HTML}{000000}
\tikzset{psnrlabel/.style={inner sep=1pt, font=\tiny, text=psnrfg, fill=psnrbg, fill opacity=0.55, text opacity=1}}
\begin{figure*}[t]
\centering
\includegraphics{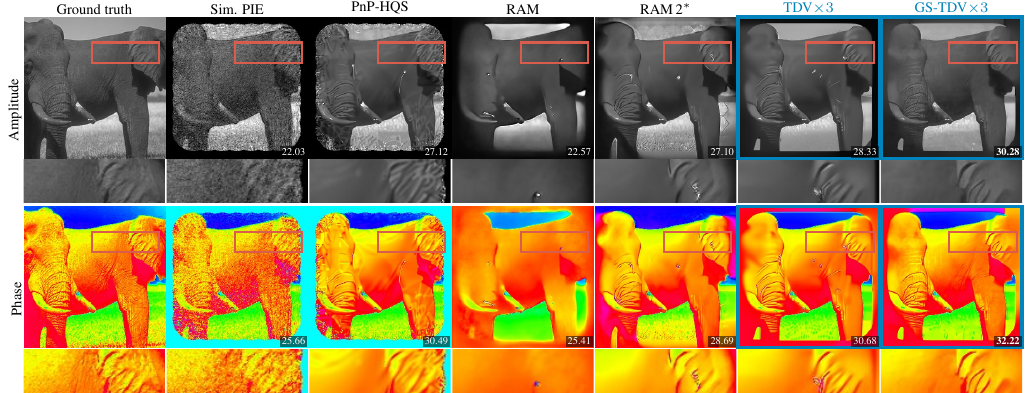}
\caption{Qualitative results on the non-linear ptychography problem ($7\times7$ probes, $\alpha=30$): amplitude and phase of one complex-valued image. PSNR (dB), computed after excluding a 40-pixel border on all sides to avoid boundary effects, is shown in the lower right corner of each image, best value in bold; our methods are framed in blue; the region in the red box is enlarged below each image. The phase (cyclic hue colormap) is shown after aligning its global offset to the ground truth.}
\label{fig:qual_main_ptych}
\end{figure*}

\begin{table}[t]
\centering
\caption{Out-of-distribution evaluation on multi-coil MRI (150 slices of the fastMRI brain validation set) and CT (LoDoPaB-CT test set) with Gaussian noise (60 views) or log-Poisson noise (128 views). Best values are \textbf{bolded} and second-best are \underline{underlined}.}
\label{tab:mcmri_ct_ood_benchmarks}
\footnotesize
\setlength{\tabcolsep}{2.5pt}
\resizebox{\columnwidth}{!}{%
\begin{tabular}{l|cc|cc|cc|cc}
\toprule
 & \multicolumn{2}{c}{MRI $\times4$} & \multicolumn{2}{c}{MRI $\times8$} & \multicolumn{2}{c}{CT (Gaussian)} & \multicolumn{2}{c}{CT (log-Poi.)} \\
\cmidrule(lr){2-3} \cmidrule(lr){4-5} \cmidrule(lr){6-7} \cmidrule(lr){8-9}
Model & PSNR & SSIM & PSNR & SSIM & PSNR & SSIM & PSNR & SSIM \\
\midrule
TDV$\times3$ & \underline{46.26} & \textbf{0.9903} & 37.87 & \textbf{0.9654} & \underline{33.50} & \textbf{0.8726} & \underline{31.18} & \underline{0.8438} \\
TDV$\times4$ & \textbf{46.33} & \textbf{0.9903} & 37.57 & 0.9586 & \textbf{33.51} & \underline{0.8724} & 31.15 & 0.8403 \\
GS-TDV$\times3$ & 44.68 & \underline{0.9836} & \textbf{38.13} & \underline{0.9604} & 33.27 & 0.8693 & 31.10 & 0.8426 \\
GS-TDV$\times4$ & 44.59 & 0.9814 & \underline{38.11} & 0.9593 & 33.40 & 0.8713 & \textbf{31.20} & \textbf{0.8457} \\
RAM & 39.92 & 0.9510 & 35.33 & 0.9198 & 31.09 & 0.8437 & 28.96 & 0.8114 \\
GS-PnP & 42.14 & 0.9716 & 35.94 & 0.9473 & 32.60 & 0.8609 & 29.05 & 0.7977 \\
DPIR & 37.75 & 0.9537 & 31.01 & 0.9110 & 28.85 & 0.7950 & 29.80 & 0.8206 \\
DiffPIR & 30.49 & 0.7747 & 22.61 & 0.5662 & 32.91 & 0.8631 & 29.39 & 0.8124 \\
\midrule
RAM\,2$^\ast$ & 42.71 & 0.9768 & 38.05 & 0.9509 & 33.51 & 0.8749 & 30.90 & 0.8422 \\
\bottomrule
\end{tabular}%
}
\end{table}

\subsection{Non-Linear Inverse Problems}
\label{sec:nonlinear}

Since the energy is independent of the forward operator, TDV applies directly to non-linear problems, where only the data term changes. We consider ptychography and non-linear deblurring; the setups are detailed in \suppref{sec:suppl_nonlinear}.

\paragraph{Ptychography.}
This is a phase retrieval problem with the non-linear forward operator $\bH\bx=|\bA\bx|$ and shot noise; see \cref{tab:ptychography} for the results. We exclude a 40-pixel border from the PSNR calculation because some pixels near the boundary do not contribute to the measurement.
We follow the setup of \cite{denker2025plug} and compare with PnP-HQS, the simultaneous PIE algorithm and RAM (RAM\,2 for reference).
All TDV variants outperform the best baseline, PnP-HQS; the best variant gains $0.7$--$2.6$\,dB in amplitude and $0.7$--$2.0$\,dB in phase, while RAM performs poorly ($18$--$24$\,dB).
\Cref{fig:qual_main_ptych} shows the reconstructed amplitude and phase of one image; further examples are in \suppref{sec:suppl_qualitative}.

\begin{table}[t]
\centering
\caption{Ptychography results on complex-valued CBSD68 for $7\times7$ and $11\times11$ probes and shot-noise levels $\alpha=20$ and $\alpha=30$ (Mean PSNR in dB of the amplitude and the phase). Best values are \textbf{bolded} and second-best are \underline{underlined}.}
\label{tab:ptychography}
\footnotesize
\setlength{\tabcolsep}{2.5pt}
\resizebox{\columnwidth}{!}{
\begin{tabular}{l|cc|cc|cc|cc}
\toprule
&\multicolumn{4}{c}{$7\times 7$ probes}&\multicolumn{4}{c}{$11\times 11$ probes}\\
\cmidrule(lr){2-5} \cmidrule(lr){6-9}
 & \multicolumn{2}{c}{$\alpha=20$} & \multicolumn{2}{c}{$\alpha=30$} & \multicolumn{2}{c}{$\alpha=20$} & \multicolumn{2}{c}{$\alpha=30$} \\
\cmidrule(lr){2-3} \cmidrule(lr){4-5} \cmidrule(lr){6-7} \cmidrule(lr){8-9}
Model & Amp. & Phase & Amp. & Phase & Amp. & Phase & Amp. & Phase \\
\midrule
TDV$\times3$ & 29.01 & \underline{33.30} & 26.55 & 30.58 & \underline{31.82} & \textbf{36.45} & 29.65 & 34.22 \\
TDV$\times4$ & \textbf{29.10} & \underline{33.30} & 26.84 & 30.98 & \textbf{31.85} & \underline{36.43} & 29.70 & 34.20 \\
GS-TDV$\times3$ & \underline{29.09} & \textbf{33.35} & \underline{27.06} & \underline{30.99} & 31.77 & 36.36 & \textbf{29.90} & \textbf{34.48} \\
GS-TDV$\times4$ & 29.06 & 33.26 & \textbf{27.08} & \textbf{31.05} & 31.78 & 36.38 & \underline{29.86} & \underline{34.41} \\
RAM & 18.05 & 23.01 & 17.54 & 22.53 & 18.73 & 23.65 & 18.27 & 23.37 \\
PnP-HQS & 27.91 & 32.34 & 24.50 & 29.07 & 31.17 & 35.74 & 28.70 & 33.18 \\
Sim. PIE & 22.87 & 27.30 & 20.02 & 24.41 & 27.80 & 32.07 & 24.91 & 29.21 \\
\midrule
RAM\,2$^\ast$ & 27.65 & 31.12 & 25.17 & 28.56 & 30.04 & 34.21 & 28.14 & 32.14 \\
\bottomrule
\end{tabular}
}
\end{table}

\paragraph{Non-linear deblurring.}
Here, the forward operator is the pretrained KernelWizard network, and we follow the setup of DEFT~\cite{denker2024deft} on 1000 ImageNet images.
The results are listed in \cref{tab:nonlinear_deblur}.
TDV outperforms the diffusion-based DPS and RED-diff in all metrics and even DEFT in PSNR ($+1.2$\,dB), although DEFT was fine-tuned on paired data, whereas TDV has never seen ImageNet images. In contrast to the other experiments, GS-TDV is clearly worse than TDV here ($-2.9$\,dB PSNR, $+0.05$ LPIPS) and below DEFT, but it still outperforms DPS and RED-diff.

\begin{table}[t]
\caption{Non-linear deblurring results on ImageNet (1000 test samples; Mean PSNR in dB, SSIM and LPIPS). Best values are \textbf{bolded} and second-best are \underline{underlined}; DEFT is excluded from the ranking. The setup and the comparison values (DPS, RED-diff, DEFT) are taken from the DEFT paper \cite{denker2024deft}.}
\label{tab:nonlinear_deblur}
\small
\setlength{\tabcolsep}{2.5pt}
\resizebox{\columnwidth}{!}{%
\begin{tabular}{l|cccccc|c}
\toprule
Metric & DPS & RED-diff & TDV$\times3$ & TDV$\times4$ & GS-TDV$\times3$ & GS-TDV$\times4$ & DEFT$^\ast$ \\
\midrule
PSNR  & 17.57 & 21.21 & \textbf{26.36} & \underline{26.20} & 23.49 & 23.47 & 25.16 \\
SSIM  & 0.39  & 0.53  & \textbf{0.78}  & \underline{0.77}  & 0.71  & 0.71  & 0.79 \\
LPIPS & 0.42  & 0.42  & \textbf{0.21}  & \textbf{0.21}     & 0.26  & \underline{0.25} & 0.09 \\
\bottomrule
\end{tabular}%
}
{\scriptsize $^\ast$DEFT uses supervised training on paired data}
\end{table}

\subsection{Self-supervised Fine-tuning with SURE}
\label{sec:adaptation}
We start with the Stage~\stg{3} weights and the parameters calibrated on the validation split, and fine-tune all weights on the noisy test measurements with the SURE loss of \cref{sec:application}.
No clean images enter the weight updates and model selection is performed based on the PSNR on the calibration validation images. RAM is fine-tuned in the same way. 
Implementation details are given in \suppref{sec:suppl_sure}.

\Cref{tab:sure_comparison_cbsd68_gray} reports grayscale inpainting and medium motion deblurring on BSD68. Fine-tuning improves every model on both tasks, by $0.02$--$0.42$\,dB. The gains are largest for motion deblurring with TDV ($+0.36$\,dB) and for inpainting with RAM ($+0.42$\,dB), and small for TDV on inpainting ($+0.02$\,dB), where the calibrated model is already the best. As SURE only measures the error in the range of $\bH$, the gains stem from a better adaptation to the measurement noise and operator, not from information in its null space.

\begin{table}[t]
\centering
\caption{SURE fine-tuning on BSD68 (grayscale): inpainting and motion deblurring (medium). Mean PSNR in dB. Models marked (FT) are fine-tuned with SURE on the noisy test measurements; the others use the calibrated parameters from the supervised calibration. Best/second-best values are \textbf{bolded}/\underline{underlined}.}
\label{tab:sure_comparison_cbsd68_gray}
\small
\setlength{\tabcolsep}{6pt}

\setlength{\tabcolsep}{2.5pt}
\resizebox{\columnwidth}{!}{%
\begin{tabular}{l|cc|cc|cc}
    \toprule
     & \multicolumn{2}{c}{TDV$\times3$} & \multicolumn{2}{c}{GS-TDV$\times3$} & \multicolumn{2}{c}{RAM}  \\
     \cmidrule(lr){2-3} \cmidrule(lr){4-5} \cmidrule(lr){6-7}
    Problem & base & FT & base & FT & base & FT \\ \midrule
    Inpainting & \underline{28.30} & \textbf{28.32} & 28.02 & 28.21 & 27.76 & 28.18 \\
    Motion deblurring (med.) & 26.85 & \textbf{27.21}& 27.03& \underline{27.14}& 26.89& 27.09 \\
\bottomrule
\end{tabular}%
}
\end{table}

\subsection{Ablations}\label{sec:ablation}
We study the effect of the training stages, the number of scales, and the choice of solver.

\paragraph{Training stages.}
We evaluate on Urban100 for inpainting and medium motion deblurring with the color network, as in Mode~1 (L-BFGS, no final denoising step), with $(\sigma,\lambda)$ re-tuned for each variant.
\Cref{tab:tdv_ablation_phases_urban} compares TDV$\times3$ after Stage~\stg{1}, \stg{1}+\stg{2} and \stg{1}+\stg{2}+\stg{3}.
Each stage improves the PSNR: the conditioner adaptation of Stage~\stg{2} adds $0.6$\,dB for inpainting and $0.6$\,dB for motion deblurring, and the bilevel training of Stage~\stg{3} another $1.0$\,dB and $0.5$\,dB, for a total of $1.7$\,dB and $1.1$\,dB over the denoising-based Stage~\stg{1}.
The full model needs the most solver steps for both problems ($297$ and $259$ steps, versus $120$--$219$ and $81$--$163$ after the earlier stages).
We hypothesize that the regularizers of Stages~\stg{1} and \stg{2} are smoother due to their training objective, which makes the variational problem easier to solve and thus requires fewer steps.

\begin{table}[t]
\centering
\caption{Ablation of the training stages for color TDV$\times3$ on Urban100: PSNR (dB) and number of solver steps (mean $\pm$ std). Best values are \textbf{bolded} and second-best are \underline{underlined}.}
\label{tab:tdv_ablation_phases_urban}
\footnotesize
\resizebox{\columnwidth}{!}{
\begin{tabular}{lcccc}
\toprule
Phase & \multicolumn{2}{c}{Inpainting} & \multicolumn{2}{c}{Motion Deblurring (Medium)} \\
\cmidrule(lr){2-3} \cmidrule(lr){4-5}
  & PSNR & Steps & PSNR & Steps \\
\midrule
\stg{1} & 28.41 & \textbf{120.4} $\pm$ 67.5 & 27.44 & \underline{162.6} $\pm$ 279.9 \\
\stg{1}+\stg{2} & \underline{29.04} & \underline{219.3} $\pm$ 132.1 & \underline{28.01} & \textbf{80.8} $\pm$ 25.2 \\
\stg{1}+\stg{2}+\stg{3} & \textbf{30.07} & 296.7 $\pm$ 152.4 & \textbf{28.54} & 259.0 $\pm$ 111.8 \\
\bottomrule
\end{tabular}
}
\end{table}

\paragraph{Number of scales.}
TDV$\times4$ has four times as many parameters as TDV$\times3$ but improves the PSNR by at most $0.1$\,dB on all tasks (\cref{tab:main_color}); the cheaper three-scale network is therefore the default.

\begin{figure}[t]
\centering
\includegraphics[width=.95\linewidth]{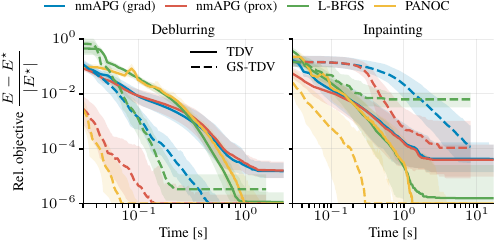}
\caption{Solver comparison on grayscale deblurring (medium motion blur) and inpainting for all BSD68 images. The relative objective $\frac{E-E^\star}{|E^\star|}$ of \eqref{eq:var_prob} is plotted over the wall-clock time (median and 10-90\% range), where $E^\star$ is the lowest energy reached.}
\label{fig:optimizer_comparison}
\end{figure}

\paragraph{Solvers and runtime.} 
Different solvers converge to similar reconstructions, so the solver is a runtime choice (details in \suppref{sec:suppl_optimization}).
The iterative solvers are the main cost compared with feed-forward models (\cref{tab:runtime_main}; \suppref{tab:runtime_cbsd68}).
\Cref{fig:optimizer_comparison} compares nmAPG \cite{li2015accelerated} (gradient and proximal data term), L-BFGS \cite{liu1989limited} and PANOC \cite{stella2017simple,bodard2026panoc} on grayscale deblurring and inpainting for all 68 CBSD68 images on a single NVIDIA RTX 6000 GPU.
For TDV, the four solvers behave alike: the median time to reach a relative objective of $10^{-3}$ is $0.3$--$0.5$\,s on both tasks, and L-BFGS stops earliest by a small margin.
For GS-TDV, solvers using the proximal mapping of the data term are fastest: PANOC reaches $10^{-3}$ after $0.03$\,s (deblurring) and $0.09$\,s (inpainting) and stops after $0.31$\,s at most (median), whereas nmAPG with the gradient of the data term needs $0.11$\,s and $3.4$\,s, respectively.
On inpainting, L-BFGS meets its stopping criterion before reaching a relative objective of $10^{-3}$, so it terminates early at a slightly higher energy.

\section{Limitations}
\label{sec:limitations}
Reconstruction with TDV is iterative and therefore slower than with feed-forward models such as RAM (\cref{tab:runtime_main}). The parameters $\sigma$ and $\lambda$ need to be calibrated per task on a small validation set with ground truth or with SURE.
The SURE fine-tuning assumes Gaussian noise with a known noise level.
Alternative formulations that also handle unknown noise levels and other noise models, such as UNSURE~\cite{tachella2025unsure}, are left for future work.

Since the energy is nonconvex, only convergence to critical points is guaranteed, and as for any learned prior, hallucination-like artifacts can occur. Finally, our approach requires a known forward model, and the medical experiments are retrospective simulations. The larger commercial RAM\,2, which we include for reference only, remains ahead on image restoration, but its training data are undisclosed.

\section{Conclusion}
\label{sec:conclusion}
We presented a noise-conditioned learned TDV energy that is trained on natural-image denoising only and reused for inverse problems by swapping the data term and calibrating two scalars on a few validation images.
Without task-specific training, it is competitive with the end-to-end RAM on deblurring, inpainting and super-resolution with a fraction of its parameters, clearly outperforms it on MRI, CT and ptychography, and outperforms the diffusion-based DPS and RED-diff on non-linear deblurring.
Self-supervised SURE fine-tuning adapts the energy further using only noisy measurements.
These results show that an explicit regularizer need not trade accuracy for generality.

\section*{LLM Usage Statement}
OpenAI's ChatGPT, Anthropic's Claude and Google's Gemini were used to assist with code development, implementation, and debugging as well as for light text-editing and proofreading. All AI-assisted code and suggestions were reviewed and validated by the authors. 

{
    \small
    \bibliographystyle{ieeenat_fullname}
    \bibliography{cvpr/main}
}

\clearpage
\appendix
\setcounter{figure}{0}\setcounter{table}{0}
\renewcommand{\thefigure}{A\arabic{figure}}\renewcommand{\thetable}{A\arabic{table}}
\renewcommand{\theHfigure}{A\arabic{figure}}\renewcommand{\theHtable}{A\arabic{table}}

\section{Architecture of the noise-conditioned TDV}
\label{sec:suppl_architecture}
\Cref{fig:architecture} details the noise-conditioned energy; red parts are new compared to the original TDV~\cite{kobler2020total,kobler2022total}.

With $C=32$ channels, the energy is $\Reg(\bx,\sigma)=\frac1C\sum_{c,p}\alpha_c(\sigma)\,\psi([\Psi_\sigma(\bW\,s(\sigma)\bx)]_{c,p})$ with $\psi(z)=\log\cosh z$.
$\bW$ is a bias-free zero-mean $3{\times}3$ convolution with unit-norm filters, and $\Psi_\sigma$ stacks $M=3$ macro-blocks.
Each macro-block is a U-Net-type pass over $S\in\{3,4\}$ scales with channel widths $C\,m^{i-1}$ ($m=1.5$ for gray, $m=2$ for color).
On every scale a residual micro-block $\mu_\sigma(h)=h+\mathrm{conv}_2\big(s_{\mathrm{out}}\odot\mathrm{Swish}(s_{\mathrm{in}}\odot\mathrm{conv}_1(h))\big)$ with bias-free $3{\times}3$ convolutions is applied on the way down and, except on the coarsest scale, again on the way up.
Down- and upsampling use stride-$2$ $3{\times}3$ convolutions whose filters are smoothed by a binomial $5{\times}5$ kernel (anti-aliasing); features are carried across macro-blocks on every scale.
One conditioner maps $\sigma$ to all gains $(s,\alpha_c,s_{\mathrm{in}},s_{\mathrm{out}})$ as $\mathrm{softplus}(b+\mathrm{MLP}(\varphi(\sigma)))/\ln2$, where $\varphi$ are sine and cosine features of $\log\sigma$ and $b$ is a learned offset.

$\nabla\Reg=s(\sigma)\,J^{\top}(\tanh(z)\odot\alpha/C)$ is computed analytically with transposed convolutions and cached activation slopes, where $z$ is the pre-potential output and $J$ its Jacobian.
The Hessian-vector product is exact (forward-over-reverse; Gauss--Newton term plus the curvature term from $\mathrm{Swish}''$) and matches autograd up to a relative error of about $7\cdot10^{-4}$ in fp32.
Energy and gradient are compiled with \texttt{torch.compile}; the Hessian-vector product runs eagerly because compilation changed its result by $1$--$10\%$.
Parameter counts: color $2{,}121{,}506$ ($S{=}3$) and $8{,}466{,}722$ ($S{=}4$); gray $1{,}004{,}354$ and $2{,}405{,}330$.

\usetikzlibrary{arrows.meta, positioning, calc, fit}

\colorlet{old}{my-blue}
\colorlet{oldfill}{my-blue!15}
\colorlet{new}{my-red}
\colorlet{newfill}{my-red!15}
\colorlet{samp}{my-green}

\begin{figure}[t]
\centering
\resizebox{\columnwidth}{!}{%
\begin{tikzpicture}[
    font=\scriptsize,
    >=Stealth,
    blk/.style={draw=old, fill=oldfill, rounded corners=1.5pt, minimum height=0.62cm, minimum width=0.7cm, inner sep=2pt, align=center, line width=0.5pt},
    nblk/.style={draw=new, fill=newfill, rounded corners=1.5pt, minimum height=0.62cm, inner sep=2pt, align=center, line width=0.8pt},
    flow/.style={->, line width=0.5pt},
    nflow/.style={->, draw=new, line width=0.8pt},
    sflow/.style={->, draw=samp, line width=0.9pt},
    cond/.style={->, dashed, draw=new, line width=0.6pt},
    rail/.style={draw=new, dashed, line width=0.6pt},
    plus/.style={circle, draw=old, fill=my-white, inner sep=0.5pt, line width=0.5pt},
    mul/.style={circle, draw=new, fill=newfill, inner sep=0.4pt, line width=0.7pt},
    panel/.style={font=\scriptsize\bfseries, anchor=west},
    dots/.style={inner sep=0pt},
]

\node[panel] at (-0.3, 3.55) {(a) Energy $\Reg(\bx,\sigma)$ with $\sigma$-conditioning};

\node[nblk, minimum width=0.6cm] (sig) at (0.2, 2.65) {$\sigma$};
\node[nblk, right=0.3cm of sig] (ff) {Fourier\\feat.};
\node[nblk, right=0.3cm of ff] (mlp) {MLP};
\node[nblk, right=0.3cm of mlp] (gains) {gains\\$s_{\mathrm{in}},s_{\mathrm{out}},\alpha$};
\draw[nflow] (sig) -- (ff);
\draw[nflow] (ff) -- (mlp);
\draw[nflow] (mlp) -- (gains);

\node (x) at (0, 0) {$\bx$};
\node[mul, right=0.25cm of x] (m0) {$\times$};
\node[blk, right=0.25cm of m0] (K) {$\bW$};

\foreach \n/\px/\py in {a1/2.85/0, b1/4.35/0, a2/2.85/-2.6, b2/4.35/-2.6, c/3.6/-3.9,
                        A1/5.95/0, B1/7.45/0, A2/5.95/-2.6, B2/7.45/-2.6, C/6.7/-3.9}
  \node[blk] (\n) at (\px, \py) {$\mu$};

\node[draw=old, dashed, rounded corners=3pt, fit=(a1)(b1)(c), inner xsep=0.25cm, inner ysep=0.5cm,
      label={[font=\scriptsize, text=old]above:macro-block $1$}] {};
\node[draw=old, dashed, rounded corners=3pt, fit=(A1)(B1)(C), inner xsep=0.25cm, inner ysep=0.5cm,
      label={[font=\scriptsize, text=old]above:macro-block $M$}] {};

\draw[flow] (x) -- (m0);
\draw[flow] (m0) -- (K);
\draw[flow] (K.east) -- (a1.west);

\draw[flow] (a1) -- (b1);
\draw[flow] (a2) -- (b2);
\draw[flow] (A1) -- (B1);
\draw[flow] (A2) -- (B2);

\foreach \px in {2.85, 5.95} {
  \draw[sflow] (\px,-0.31) -- (\px,-0.8);
  \node[dots] at (\px,-1.3) {$\vdots$};
  \draw[sflow] (\px,-1.8) -- (\px,-2.29);
}
\foreach \px in {4.35, 7.45} {
  \draw[sflow] (\px,-0.8) -- (\px,-0.31);
  \node[dots] at (\px,-1.3) {$\vdots$};
  \draw[sflow] (\px,-2.29) -- (\px,-1.8);
}
\draw[sflow] (a2.south) -- (c.north west);
\draw[sflow] (c.north east) -- (b2.south);
\draw[sflow] (A2.south) -- (C.north west);
\draw[sflow] (C.north east) -- (B2.south);

\draw[flow] (b1.east) -- (5.0,0);       \node[dots] at (5.15,0) {$\cdots$};      \draw[flow] (5.3,0) -- (A1.west);
\draw[flow] (b2.east) -- (5.0,-2.6);    \node[dots] at (5.15,-2.6) {$\cdots$};   \draw[flow] (5.3,-2.6) -- (A2.west);
\draw[flow] (c.east) -- (5.0,-3.9);     \node[dots] at (5.15,-3.9) {$\cdots$};   \draw[flow] (5.3,-3.9) -- (C.west);

\node[anchor=east, font=\scriptsize, text=my-gray] at (1.9, -0.65) {scale $1$};
\node[anchor=east, font=\scriptsize, text=my-gray] at (1.9, -2.6) {$S{-}1$};
\node[anchor=east, font=\scriptsize, text=my-gray] at (1.9, -3.9) {$S$};

\node[nblk, minimum width=0.6cm] (psi) at (8.55, 0) {$\psi$};
\node[mul, right=0.2cm of psi] (m1) {$\times$};
\node[blk, minimum width=0.5cm, right=0.2cm of m1] (sum) {$\sum$};
\draw[flow] (B1) -- node[above, font=\scriptsize] {$C$} (psi);
\draw[flow] (psi) -- (m1);
\draw[flow] (m1) -- (sum);
\draw[flow] (sum.east) -- ++(0.3,0) node[right] {$\Reg$};

\draw[rail] (gains.south) -- ++(0,-0.65) coordinate (busR);
\path (m0.north west) ++(-0.3,0) coordinate (t0);  \coordinate (bl0) at (t0 |- busR);
\path (m1.north west) ++(-0.3,0) coordinate (t1);  \coordinate (bl1) at (t1 |- busR);
\draw[rail] (bl0) -- (bl1);
\draw[cond] (bl0) -- (m0.north west);
\draw[cond] (bl1) -- (m1.north west);
\coordinate (trunk) at (2.05, 0);
\draw[rail] (trunk |- busR) -- (2.05, -3.32);
\draw[rail] (2.05, 0.58) -- (6.85, 0.58);
\draw[rail] (2.05, -2.02) -- (6.85, -2.02);
\draw[rail] (2.05, -3.32) -- (6.07, -3.32);
\foreach \n in {a1, b1, A1, B1, a2, b2, A2, B2, c, C} {
  \draw[cond] ($(\n.north west)+(-0.28,0.27)$) -- (\n.north west);
}

\node[panel] at (-0.3, -4.95) {(b) Micro-block $\mu$ (every one is $\sigma$-conditioned)};
\node (xl) at (0.0, -6.5) {$\bx_\ell$};
\node[blk, right=0.2cm of xl] (c1) {conv$_1$};
\node[mul, right=0.2cm of c1] (si) {$\times$};
\node[nblk, right=0.2cm of si] (sw) {Swish};
\node[mul, right=0.2cm of sw] (so) {$\times$};
\node[blk, right=0.2cm of so] (c2) {conv$_2$};
\node[plus, right=0.25cm of c2] (p) {$+$};
\node[right=0.2cm of p] (xo) {$\bx_{\ell+1}$};
\draw[flow] (xl) -- (c1);
\draw[flow] (c1) -- (si);
\draw[flow] (si) -- (sw);
\draw[flow] (sw) -- (so);
\draw[flow] (so) -- (c2);
\draw[flow] (c2) -- (p);
\draw[flow] (p) -- (xo);
\draw[flow] ($(xl.east)+(0.1,0)$) -- ++(0,-0.65) -| (p.south);
\node[nblk, anchor=south] (gi) at ($(si.north west)+(-0.3,0.45)$) {$s_{\mathrm{in}}$};
\node[nblk, anchor=south] (go) at ($(so.north west)+(-0.3,0.45)$) {$s_{\mathrm{out}}$};
\draw[cond] (gi.south) -- (si.north west);
\draw[cond] (go.south) -- (so.north west);
\node[draw=my-gray, dotted, rounded corners=3pt, fit=(xl)(xo)(gi)(go), inner xsep=0.15cm, inner ysep=0.3cm] (zoom) {};
\coordinate (zref) at (7.9, 0);
\draw[my-gray, dotted] (B2.south east) -- (zref |- zoom.north);
\end{tikzpicture}}
\caption{Architecture of the noise-conditioned TDV; red marks what is new compared to TDV (noise conditioning), green marks down-/upsampling.
(a)~Rows are scales (first and last two shown, dots stand for the rest) and columns are macro-blocks (first and last shown); every macro-block is a UNet with skip connections on each scale, and features are carried across macro-blocks on every scale.
All $C$ channels are kept and mapped through $\psi=\log\cosh$.
A Fourier-feature MLP turns $\sigma$ into gains that scale the input, the output and every micro-block; the dashed arrows enter each block at its upper left.
(b)~A micro-block $\mu$ is residual with $\sigma$-dependent gains around Swish.}
\label{fig:architecture}
\end{figure}
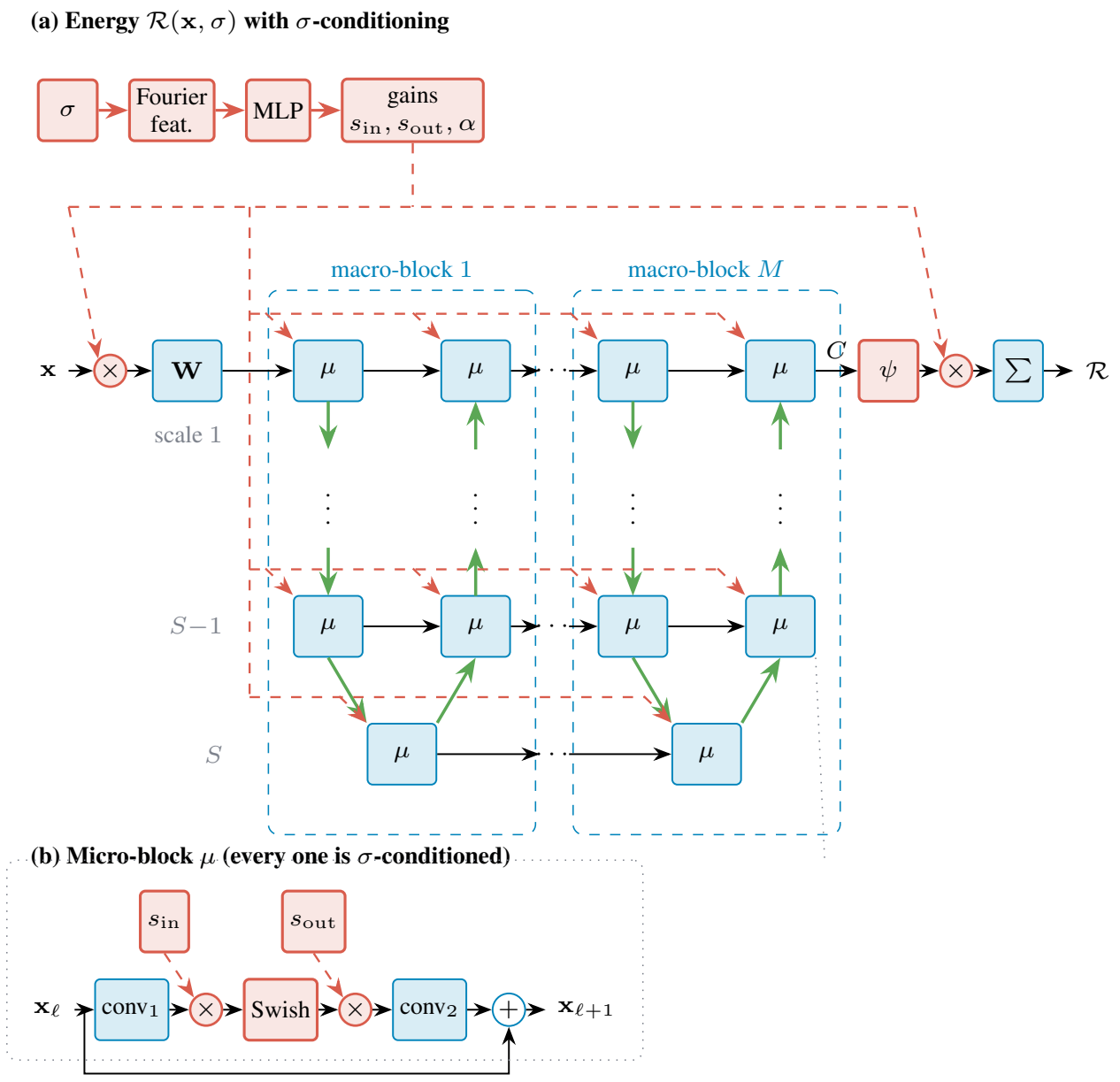

\begin{table}[ht]
\centering
\caption{Trainable parameter counts of tested reconstruction models. TDV, GS-TDV, GSPnP and DPIR use separate networks for color (3-channel) images and grayscale (1-channel) images (multi-coil MRI and CT); RAM, RAM2 and DiffPIR use a single network for both.}
\label{tab:model_parameters}
\small
\begin{tabular}{lcc}
\toprule
Model & Color & Grayscale \\
\midrule
TDV$\times3$ & 2,121,506 & 1,004,354 \\
TDV$\times4$ & 8,466,722 & 2,405,330 \\
\midrule
GS-TDV$\times3$ & 2,121,506 & 1,004,354 \\
GS-TDV$\times4$ & 8,466,722 & 2,405,330 \\
\midrule
RAM & \multicolumn{2}{c}{35,618,813} \\
\midrule
GSPnP & 17,010,624 & 17,008,320 \\
DPIR & 32,640,960 & 32,638,656 \\
DiffPIR & \multicolumn{2}{c}{552,814,086} \\
\midrule
RAM2* & \multicolumn{2}{c}{358,914,480} \\
\bottomrule
\end{tabular}
\end{table}

\section{Training Details}
\label{sec:suppl_training}
All stages use the DRUNET images (JPEG quality $0.95$), random $256{\times}256$ crops with flips and $90^\circ$ rotations (gray: luminance) and $50$ held-out validation images.
$\by=\bx+\sigma\eta$ with $\sigma\sim\mathcal U([1,30]/255)$ (gray) or $\mathcal U([1,40]/255)$ (color); the conditioner range $[\sigma_{\min},\sigma_{\max}]$ is the same interval.
The loss is $128^2\cdot\mathrm{MSE}$; color models add LPIPS with weight $2$.
We use SOAP (weight decay $10^{-2}$) with cosine learning-rate decay to $1\%$ and gradient-norm clipping, and keep the checkpoint with the best validation PSNR at $\sigma\in\{8,25\}/255$ (except in the final refinement steps of Stage~1).
The conditioner uses $8$ Fourier features ($0.5$ to $3$ cycles of $\log\sigma$ over $[\sigma_{\min},\sigma_{\max}]$) and $64$ hidden SiLU units.
Its offsets start at $0$ (gains $1$) except $\log 0.01$ for $\alpha$; the last MLP layer starts near zero.

\begin{table*}[t]
\centering
\small
\caption{Hyperparameters and approximate runtimes of the three training stages. Stage~\stg{1} penalizes $\max(\|\Hess\Reg\|_2^2,0.9)$ at $w\hat\bx+(1-w)\by$, $w\sim\mathcal U(0,1)$, with $\hat\bx$ the denoiser output; Stages 2 and 3 penalize $\|\Hess\Reg\|_2^2$ (no hinge) at $w\bx^\star+(1-w)\by$. The conditioner curvature penalty (weight $5{\cdot}10^{-4}$) acts in all stages. Runtimes are approximate wall-clock times on a single NVIDIA RTX 6000 Pro GPU.}

\setlength{\tabcolsep}{3pt}
\begin{tabular}{@{}lllrrrrll@{}}
\toprule
Stage & Phase & trains & steps & batch & lr & clip & Hessian penalty & Runtime \\
\midrule
\multirow[t]{2}{*}{\stg{1}} & \multirow[t]{2}{*}{pretraining} & all & 800k & 32 & $10^{-3}$ & 20 & $0.3$, every 100 steps & \multirow[t]{2}{*}{$\approx3$ days} \\
& & all & 2k & 32 & $2{\cdot}10^{-4}$ & 20 & $0.1$, every step & \\
\stg{2} & conditioner (IFT) & conditioner & 1.4k & 16 & $10^{-3}$ & 15 & $10^{-4}$ & $\approx0.5$ days \\
\stg{3} & bilevel & all & 15k & 16 & $5{\cdot}10^{-4}$ & 30 & $10^{-4}$ & $\approx2$ days \\
\bottomrule
\end{tabular}
\label{tab:training_details}
\end{table*}

The spectral norm is computed by accelerated power iteration~\cite{austin2024dynamically} (at most $50$ iterations, tolerance $10^{-3}$) on the exact Hessian-vector product.
The conditioner penalty $\mathcal C$ in the training objectives (weight $\mu=5{\cdot}10^{-4}$, all stages) promotes a smooth dependence of the energy on $\sigma$.
Let $h(\sigma)\in\mathbb R^{H}$ ($H=64$) be the hidden SiLU features of the conditioner MLP for the Fourier features $\varphi(\sigma)$.
On an equispaced grid $\ell_k=\log\sigma_{\min}+(k-1)\Delta$, $k=1,\dots,n$, with $n=128$ and $\Delta=\frac{\log\sigma_{\max}-\log\sigma_{\min}}{n-1}$, we set
\begin{equation}
\mathcal C(\theta)=\frac1{(n-2)H}\sum_{k=2}^{n-1}\Big\|\frac{h(e^{\ell_{k+1}})-2h(e^{\ell_k})+h(e^{\ell_{k-1}})}{\Delta^2}\Big\|_2^2,
\end{equation}
a finite-difference estimate of the mean squared second derivative $\|\partial_{\log\sigma}^2 h\|^2$ over the noise range, which depends only on the conditioner parameters.
The lower-level problem is solved with nmAPG (step size $0.1$, at most $1000$ iterations, tolerance $10^{-4}$, initialized at $\by$).
In Stages~\stg{2} and \stg{3}, the linear systems of the implicit function theorem are solved matrix-free with MINRES~\cite{paige1975solution} on Hessian-vector products of the damped lower-level energy (tolerance $10^{-5}$, damping $10^{-5}$, at most $1000$ iterations).

\section{Experimental Details}
\label{sec:suppl_experiments}
\paragraph{Variants and solvers.}
TDV minimizes the explicit energy with L-BFGS (at most $1000$ iterations, tolerance $10^{-3}$, $10^{-5}$ for MRI), without a final denoising step.
GS-TDV runs PANOC with the proximal map of the data term (at most $1000$ iterations, $500$ for MRI, tolerance $10^{-3}$), followed by one denoising step $\bx-\nabla\Reg(\bx,\sigma_{\mathrm{den}})$.
Color networks serve all photographic tasks, grayscale networks MRI, CT and the grayscale photographic tables.

\paragraph{Tasks.}
\Cref{tab:tasks} lists the operators; images lie in $[0,1]$.
The deblurring kernels ($31\times31$) and difficulty levels follow the RAM benchmark~\cite{terris2025ram}, with one motion kernel per difficulty drawn with a fixed seed.
Inpainting keeps a fixed random $40\%$ of the pixels (seed $42$), super-resolution downsamples with a Gaussian filter.
Multi-coil MRI uses $15$ synthetic coil maps and a Cartesian mask with a fully sampled center ($8\%$ of the lines for $\times4$, $4\%$ for $\times8$).
CT uses $362\times362$ slices; the noise level of the $60$-view problem is rescaled by the operator norm, the $128$-view problem uses log-Poisson noise with $N_0=1024$.
\begin{table}[t]
\centering
\caption{Linear inverse problems from the experiments: operators, noise levels, datasets and number of test and validation images per task. Noise levels refer to images in $[0,1]$; $\sigma_{\mathrm b}$: blur width in pixels. Validation images are used only for calibration.}
\label{tab:tasks}
\scriptsize
\setlength{\tabcolsep}{2pt}
\resizebox{\linewidth}{!}{
\begin{tabular}{@{}l p{3.45cm} l r r@{}}
\toprule
Task & Operator and noise & Test data & Test & Val \\
\midrule
Gaussian deblur & $\sigma_{\mathrm b}\in\{1,2,4\}$, $\sigma\in\{0.01,0.05,0.1\}$ & \multirow{3}{*}{\shortstack[l]{LSDIR\\CBSD68\\Urban100}} & $225$ / $68$ / $90$ & $3$ / $4$ / $2$ \\
Motion deblur & random kernel, $\sigma\in\{0.01,0.05,0.1\}$ & & & \\
Inpainting, SR $\times2$/$\times4$ & $60\%$ missing, resp.\ Gaussian-filter decimation; $\sigma=0.05$ & & & \\
\addlinespace
MRI $\times4$/$\times8$ & $15$ coils, Cartesian, $\sigma=5\cdot10^{-4}$ & fastMRI brain & $150$ & $14$ \\
CT & $60$ views, Gaussian; $128$ views, log-Poisson & LoDoPaB & 128 & $5$ \\
\bottomrule
\end{tabular}}
\end{table}

\paragraph{Splits.}
Test sets are all $68$ CBSD68 images, the $90$ Urban100 images \texttt{img\_011} to \texttt{img\_100}, the $225$ LSDIR validation-split images not used for calibration, $150$ fastMRI brain slices and $128$ images from the LoDoPaB test split.
Calibration uses disjoint validation splits ($3$ LSDIR, $4$ CBSD68 taken from BSDS500, $2$ Urban100, $14$ fastMRI slices, $5$ LoDoPaB images).

\paragraph{Baselines.}
GS-PnP uses proximal gradient (at most $500$ iterations) and DPIR HQS with the DPIR schedule; DiffPIR uses $100$ steps ($1000$ for CT).
RAM\,2 is unpublished; we only know its parameter count (\cref{tab:model_parameters}).

\paragraph{Calibration.}
We maximize the validation PSNR with a compass search on a multiplicative grid (initial factor $4$, refined to $1.05$); $\lambda$ is searched along $\lambda\sigma^2$ for the variational methods. \Cref{alg:compass} gives the procedure for two parameters; methods with a single parameter use the same scheme with only the two neighbours of the one axis.
The calibrated parameters are $(\sigma,\lambda)$ for TDV and GS-PnP, $(\sigma,\lambda,\sigma_{\mathrm{den}})$ for GS-TDV, $\sigma$ for RAM, RAM\,2 and DPIR, and $(\zeta,\lambda)$ for DiffPIR.
DPIR is calibrated on the first $10$ BSDS500 images ($6$ for CT), and on the fastMRI validation slices for MRI.

\begin{algorithm}[t]
\caption{Multiplicative compass search for the calibration of $(\sigma,\lambda)$.}
\label{alg:compass}
\begin{algorithmic}[1]
\Require validation score $\mathrm{PSNR}(\sigma,\lambda)$, start $(\sigma_0,\lambda_0)$, factor $\gamma=4$, minimal factor $\gamma_{\min}=1.05$, tolerance $\tau=10^{-3}$, margin $\delta=0.05$\,dB, upper bound $\sigma_{\max}$
\State $f(a,b)\gets \mathrm{PSNR}\big(\min(a,\sigma_{\max}),\,b/\min(a,\sigma_{\max})^2\big)$ \Comment{search in $(\sigma,\,b=\lambda\sigma^2)$; evaluations are cached}
\State $(a,b)\gets(\min(\sigma_0,\sigma_{\max}),\,\lambda_0\sigma_0^2)$, \quad $s\gets f(a,b)$
\While{$\gamma>\gamma_{\min}$}
  \State $f^{\sigma}_{\pm}\gets f(a\gamma^{\pm1},\,b)$, \quad $f^{\lambda}_{\pm}\gets f(a,\,b\gamma^{\pm1})$ \Comment{four axis neighbours}
  \For{$(s_1,s_2)\in\{\pm1\}^2$} \Comment{diagonal neighbours}
    \If{$\max\big(f^{\sigma}_{s_1},\,f^{\lambda}_{s_2}\big)\ge s-\delta$}
      \State evaluate $f(a\gamma^{s_1},\,b\gamma^{s_2})$ \Comment{skipped if both adjacent axis points are clearly worse}
    \EndIf
  \EndFor
  \State $(a^\star,b^\star)\gets\arg\max$ of $f$ over all evaluated points
  \If{$f(a^\star,b^\star)>s+\tau$}
    \State $(a,b)\gets(a^\star,b^\star)$, \quad $s\gets f(a,b)$ \Comment{move, keep $\gamma$}
  \Else
    \State $\gamma\gets\sqrt{\gamma}$ \Comment{refine the grid}
  \EndIf
\EndWhile
\State \Return $\sigma=\min(a,\sigma_{\max})$, \quad $\lambda=b/\sigma^2$
\end{algorithmic}
\end{algorithm}

\paragraph{Metrics.}
PSNR, SSIM and LPIPS are averaged over the test images with a fixed noise seed; LPIPS is not computed for MRI.
For deblurring, a $16$-pixel border is excluded from all metrics.
MRI metrics are computed on the real and imaginary channels of the normalized slices.
For ptychography, we evaluate the PSNR on the amplitude and phase separately, where the phase PSNR is computed on the torus and corrects for global phase shifts.
For CT and MRI, the range in the PSNR is chosen adaptively based on the pixel range of the ground truth image.

\paragraph{Non-linear problems.}\label{sec:suppl_nonlinear}
\emph{Ptychography} measures the intensities of diffraction patterns produced by a coherent beam (probe) that sequentially illuminates overlapping regions of a sample, see \cite{allain2025phasebook, dong2023phase, rodenburg2019ptychography} for surveys. This corresponds to a phase retrieval problem with the non-linear forward operator $\bH\bx = |\bA\bx|$, where the linear operator $\bA$ collects the measurements $\bA_\ell\bx = \mathcal{F}(\bP\odot\bE_\ell\bx)$ for probe positions $\ell=1,\ldots,L$. Here, $\bE_\ell$ extracts the illuminated region, $\bP$ represents the illumination function, $\odot$ is the element-wise multiplication, and $\mathcal{F}$ is the 2D Fourier transform.
We follow the setup of \cite{denker2025plug}: we use $L=7\times 7$ or $L=11\times 11$ probe positions distributed on a uniform grid over images of size $256\times 256$ and choose $\bP$ as a circular binary mask of radius $40$ pixels. As test images, we use the center-cropped CBSD68 dataset, converted to complex images by setting the amplitude to the mean of the red and green channels and the phase to the blue channel rescaled to $[-\pi,\pi]$.
As suggested in \cite{denker2025plug,metzler2018prdeep}, we apply a shot noise model defined by $\by^2 = \max(0,(\bH\bx)^2 + \alpha(\bH\bx \odot \eta))$ for $\eta\sim\mathcal N(0,I)$, with noise levels $\alpha=20$ and $\alpha=30$. Following \cite{denker2025plug, metzler2018prdeep, yeh2015experimental}, we use a quadratic data term despite the non-Gaussian noise model.
The standard formulations of GS-PnP, DPIR and DiffPIR involve the proximal map of the data fidelity term, which is difficult to compute for ptychography. Instead, we compare with the PnP-HQS algorithm from \cite{denker2025plug}, which adapts DPIR to ptychography. We apply RAM and RAM\,2 with the scheme of \cite[Alg 2]{terris2025ram}, which alternates between estimating the measurement phase and reconstructing the image. The simultaneous PIE algorithm \cite{konijnenberg2016combining} serves as a simple baseline often used by practitioners. We report the PSNR of the reconstructed amplitude and phase; the phase PSNR uses a circular MSE and accounts for global phase offsets, since $\bH$ is invariant under global phase shifts.

\emph{Non-linear deblurring} uses the pretrained KernelWizard network from \cite{Tran_2021_CVPR} as the forward operator, which maps a sharp RGB image to a blurred image. We follow the setup of DEFT \cite{denker2024deft} and use noiseless observations with a quadratic data term. We evaluate on the same subset of $1000$ ImageNet validation images as \cite{denker2024deft}. For parameter selection, we use $10$ images from the separate ImageNet subset used for fine-tuning in DEFT. We compare with DPS \cite{chung2023diffusion}, RED-diff \cite{mardani2024variational} and DEFT \cite{denker2024deft}, which all rely on a diffusion model pretrained on ImageNet, and DEFT additionally uses supervised fine-tuning on paired data; the DEFT, DPS and RED-diff results are taken from \cite{denker2024deft}.

\paragraph{Additional observations.}
On deblurring, the gap between GS-TDV$\times4$ and RAM ranges from $-0.18$ to $+1.14$\,dB over the $18$ settings; RAM leads on Gaussian deblurring at the medium and hard levels and on two of the three datasets for hard motion blur (e.g., LSDIR, Gaussian hard: $21.86$ versus $21.91$\,dB), where it also attains the lower LPIPS.
GS-TDV$\times3$ attains a lower LPIPS than TDV$\times3$ in $23$ of the $27$ natural-image settings, presumably owing to its final denoising step, whereas TDV$\times3$ is ahead in PSNR on inpainting by $0.3$--$0.5$\,dB.

\paragraph{SURE fine-tuning.}\label{sec:suppl_sure}
The noise level $\sigma$ is known. For inpainting, only the observed entries carry noise, so $m$ in \cref{eq:sure_loss} is the number of observed entries, which are accounted for in the SURE loss.
The divergence uses a Rademacher probe with $\tau=10^{-3}$, and both reconstructions start from the same initialization, since warm-starting the perturbed solve biases the estimate.
The probes are redrawn in every epoch.
Each loss evaluation requires two solves, for $\by$ and $\by+\tau\epsilon$; pairs for which a solver does not reach its tolerance are discarded from the update, and training stops after three consecutive updates without a converged pair.
For TDV, only the weights are optimized and $\lambda$ stays fixed; for GS-TDV, $\lambda$ and $\sigma_2$ are optimized jointly with the weights.
We train for $100$ updates with batches of $4$ measurements, using SOAP (weight decay $10^{-2}$, learning rate $10^{-4}$) with cosine learning-rate decay, and validate every $10$ updates.
RAM is fine-tuned with AdamW (learning rate $10^{-5}$) on the same loss; for inpainting we add the shift-equivariance loss of equivariant imaging~\cite{chen2021equivariant} (weight $0.1$).
We keep the iterate with the best validation PSNR on the validation images.
If no paired data are available, the last measurements can instead be held out from the training, and the iterate with the smallest SURE on them is selected.

Note that in principle, SURE also allows selecting $(\sigma,\lambda)$ on a few noisy measurements without references, using fixed probes in the same search procedure as for the supervised calibration.
We have not evaluated this here.
Related estimators exist for Poisson noise, mixed Poisson--Gaussian noise, and unknown noise levels \cite{tachella2025unsure}.
In this work, we only use the Gaussian one.

\paragraph{Grayscale results.}
\Cref{tab:gray_all} repeats the natural-image evaluation with the grayscale networks.
In comparison to the color results, the TDV and GS-TDV are performing slightly better relative to the competitors, but the overall picture is similar.

\paragraph{Distribution shift.}
No TDV variant and no plug-and-play baseline is trained on any of these operators.
RAM~\cite{terris2025ram} is trained on LSDIR~\cite{li2023lsdir} (84{,}991 images, split into $512\times512$ patches) for the natural-image tasks: denoising, Gaussian and random motion deblurring ($31\times31$ kernels), inpainting with Bernoulli masks ($p\sim\mathcal U(0.3,0.9)$) and super-resolution ($\times2$, $\times4$; bicubic or bilinear downsampling), as well as pan-sharpening for color images.
For MRI it is trained on the coil-combined (single-coil) fastMRI brain-multicoil images with $\times4$ and $\times8$ undersampling, and for CT on LIDC-IDRI with a Radon transform from $10$ projection angles.
Our deblurring and inpainting settings follow its protocol, whereas our super-resolution (Gaussian filter, $\sigma=0.05$ instead of bicubic, $\sigma=0.01$), the $15$-coil MRI acquisition and the CT setups ($60$ views with Gaussian and $128$ views with log-Poisson noise) differ from its training operators.
The LSDIR test images are taken from the LSDIR validation split and are thus disjoint from the training images of RAM, as its training set size matches the LSDIR training split; CBSD68 and Urban100 are not used for its training.
For RAM\,2~\cite{blurlabs2026ram2} the training data and operators are undisclosed, so we cannot rule out an overlap with any of the test sets.

\section{Optimization}\label{sec:suppl_optimization}

\begin{table*}
\centering

\caption{Optimizer used for each problem and method in our numerical experiments. The default choices are L-BFGS for TDV and PANOC for GS-TDV. Differing choices were made because of non-smooth data terms, unavailability of proximal mappings, or better stability.}
\resizebox{\textwidth}{!}{%
\begin{tabular}{l|cccccccc}
\toprule
Method & Inpainting & SR & Linear Deblur & MRI & CT (Gauss) & CT (Log-Poisson) & Ptychography & Nonlinear Deblur \\
\midrule
TDV & L-BFGS & L-BFGS & L-BFGS & L-BFGS & L-BFGS & L-BFGS & nmAPG (grad) & Adam \\
GS-TDV & PANOC & PANOC & PANOC & PANOC & PANOC & nmAPG (grad) & nmAPG (grad) & Adam \\
\bottomrule
\end{tabular}
}
\label{tab:used_optimizers}
\end{table*}

During training and evaluation, we repeatedly solve variational problems of the form 
\begin{equation}
\argmin_{\bx}\ \left\{E(\bx) \coloneqq f(\bH\bx,\by)+\lambda\,\Reg(\bx,\sigma)\right\},
\end{equation}
The choice of the solver is therefore important for computational efficiency. In this appendix, we briefly review the solvers we use: the nonmonotone accelerated proximal gradient (nmAPG) algorithm \cite{li2015accelerated}, L-BFGS \cite{liu1989limited}, PANOC \cite{stella2017simple, bodard2026panoc}, and Adam \cite{kingma2014adam}. A practical advantage of PANOC, nmAPG, and L-BFGS is that we can use fixed hyperparameters for all experiments, avoiding problem-specific solver tuning. \Cref{tab:used_optimizers} lists the solver used for evaluation in each experiment.

\subsection{Proximal Gradient Optimizers}

Proximal gradient methods minimize functions of the form
\begin{equation}\label{eq:splitting}
J(\bx)=g(\bx)+h(\bx),
\end{equation}
where the gradient of $g$ and the proximal mapping of $h$ are available. For our variational problem \eqref{eq:var_prob}, we choose $g(\bx)=\lambda \Reg(\bx,\sigma)$ and $h(\bx)=f(\bH\bx,\by)$. For a quadratic data term $f(\by_1,\by_2)=\frac12\|\by_1-\by_2\|^2$ and a linear forward operator $\bH$, the proximal mapping of $h$ is given by
\begin{equation*}
\mathrm{prox}_{\gamma h}(\bx)
= (I+\gamma \bH^\top \bH)^{-1}
  (\bx+\gamma \bH^\top \by).
\end{equation*}
For many forward operators, including those used here for inpainting, Gaussian and motion deblurring, super-resolution, and MRI, we can apply the inverse directly without forming the full matrix. For other operators, such as the CT operator, we evaluate the proximal mapping by solving the linear system
\begin{equation*}
(I+\gamma \bH^\top \bH)\hat\bx = \bx+\gamma \bH^\top \by
\end{equation*}
using conjugate gradients. We use this splitting and the corresponding proximal mapping in the following two algorithms.

\paragraph{PANOC \cite{stella2017simple, bodard2026panoc}:} The proximal averaged Newton-type method for optimal control (PANOC) \cite{stella2017simple} combines proximal gradient steps with quasi-Newton directions computed by L-BFGS, which we describe below. A line search based on the forward--backward envelope ensures sufficient decrease. Under the assumptions of the method, every accumulation point is stationary, even for nonconvex objectives. The step size can be adapted when the smoothness constant $L$ is unknown. Here, we use the PANOC-lite variant \cite{bodard2026panoc}, which checks for sufficient decrease by evaluating the objective after applying the proximal map.

\paragraph{nmAPG (prox) \cite{li2015accelerated}:} The nonmonotone accelerated proximal gradient (nmAPG) algorithm extends accelerated proximal gradient methods such as FISTA \cite{beck2009fast} by incorporating a backtracking line search initialized with a Barzilai--Borwein step size. The method provides convergence guarantees to critical points for nonconvex problems with an $L$-smooth term. The line search does not require $L$ to be known in advance.

\subsection{Gradient-based Optimizers}

When the proximal mapping of the data term is unavailable or gradient-based optimization is more efficient, we use the gradient of the full objective.

\paragraph{L-BFGS \cite{liu1989limited}:} L-BFGS is a limited-memory quasi-Newton method that approximates the action of the inverse Hessian using a small number of recent differences between successive iterates and their gradients. A line search selects the step size along the resulting search direction.

\paragraph{nmAPG (grad) \cite{li2015accelerated}:} We can also apply nmAPG using only gradients. In the splitting \eqref{eq:splitting}, we set $g(\bx)=f(\bH\bx,\by)+\lambda \Reg(\bx,\sigma)$ and $h(\bx)=0$, so that $\mathrm{prox}_{\gamma h}(\bx)=\bx$. We use the same hyperparameters as in the proximal gradient case.

\subsection{Nonsmooth Optimization}

In our nonlinear deblurring example, the forward operator has a discontinuous derivative and the data fidelity term is not $L$-smooth. We therefore use Adam to optimize the full objective directly.

\paragraph{Adam \cite{kingma2014adam}:} Adam is a first-order method that uses running estimates of the first and second moments of the gradient to adapt the update in each coordinate. Unlike the previous solvers, Adam does not use a line search to select the overall step size. Therefore, its base learning rate requires problem-specific tuning.

\subsection{Optimizer Ablation}

\begin{table}[]
    \centering
    \caption{Comparison of the different optimizers on grayscale inpainting and motion deblurring. The PSNR values and runtimes are averaged over all $68$ test images of BSD68.}
    
    \begin{tabular}{l|cc|cc}
    \multicolumn{5}{l}{\textit{Inpainting}}\\\toprule
        &\multicolumn{2}{c}{TDVx3}&\multicolumn{2}{c}{GSTDVx3}\\
        Optimizer & PSNR & Runtime & PSNR & Runtime\\\midrule
         L-BFGS & 28.30 & 1.51 & 28.05 & 0.40 \\
         nmAPG (grad)& 28.30 & 1.67 & 28.03 & 6.85\\ \midrule
         nmAPG (prox) & 28.30 & 1.47 & 28.03 & 1.85 \\ 
         PANOC & 28.30 & 1.91 & 28.02 & 0.37 \\\bottomrule
    \end{tabular}\medskip
    
    \begin{tabular}{l|cc|cc}
    \multicolumn{5}{l}{\textit{Motion Deblurring (medium)}}\\\toprule
        &\multicolumn{2}{c}{TDVx3}&\multicolumn{2}{c}{GSTDVx3}\\
        Optimizer & PSNR & Runtime & PSNR & Runtime\\\midrule
         L-BFGS & 26.87 & 0.88 & 27.03 & 0.20 \\
         nmAPG (grad)& 26.87 & 1.06 & 27.03 & 0.69\\ \midrule
         nmAPG (prox) & 26.87 & 1.12 & 27.03 & 0.22 \\ 
         PANOC & 26.87 & 1.35 & 27.03 & 0.09 \\\bottomrule
    \end{tabular}
    \label{tab:inpainting_opt_comparison}
\end{table}

\begin{figure*}[t]
    \centering
    \includegraphics[width=0.85\linewidth]{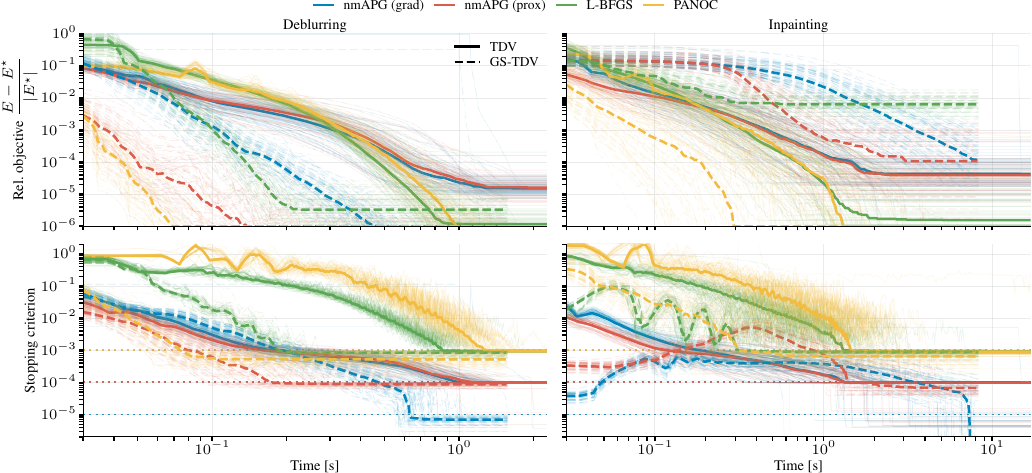}
    \caption{Convergence of the optimizers on grayscale motion deblurring (medium) and inpainting for all 68 BSD68 images, in the style of \cref{fig:optimizer_comparison} (solid: TDV, dashed: GS-TDV). Top: relative objective $\frac{E-E^\star}{|E^\star|}$ of \eqref{eq:var_prob} ($E^\star$: lowest energy reached by any solver). Bottom: stopping criterion (a relative residual) over the wall-clock time; a solver stops once it reaches its tolerance (dotted; L-BFGS and PANOC use $10^{-3}$, nmAPG $10^{-4}$, and $10^{-5}$ for nmAPG (grad) with GS-TDV). Thin lines: individual images, thick lines: medians.}
    \label{fig:inpainting_opt_comparison}
\end{figure*}

We test the optimizers on grayscale inpainting and motion deblurring at medium difficulty on all BSD68 test images, using a single NVIDIA RTX 6000 GPU. Table~\ref{tab:inpainting_opt_comparison} reports the total runtime and PSNR for each optimizer. All optimizers yield similar reconstruction quality, but their runtimes can differ substantially depending on the problem.
Figure~\ref{fig:inpainting_opt_comparison} shows how the relative objective and the stopping criterion evolve over time for each optimizer for all images. This ablation motivates our choice of L-BFGS for TDV and PANOC for GS-TDV as the default solvers for natural images.

\subsection{Number of Validation Images Ablation}

\begin{table*}[ht]
\centering
\caption{Number of validation slices $N$ used for the supervised search of the parameters: multi-coil MRI with $\times 4$ and $\times 8$ acceleration, test PSNR (dB) and SSIM on the 150 test slices of the fastMRI brain validation set, mean $\pm$ standard deviation over 10 random validation sets. For each set, the slices are drawn at random from the fastMRI brain validation volumes outside the test slices, and the sets for different $N$ are nested. The standard deviation is the sample standard deviation.}
\label{tab:mcmri_num_val_seeds_ablation_combined}
\small
\setlength{\tabcolsep}{4pt}
\resizebox{\textwidth}{!}{%
\begin{tabular}{c|cccc|cccc}
\toprule
  & \multicolumn{4}{c}{mcMRI $\times 4$} & \multicolumn{4}{c}{mcMRI $\times 8$} \\
\cmidrule(lr){2-5} \cmidrule(lr){6-9}
  & \multicolumn{2}{c}{TDVx3} & \multicolumn{2}{c}{GSTDVx3} & \multicolumn{2}{c}{TDVx3} & \multicolumn{2}{c}{GSTDVx3} \\
\cmidrule(lr){2-3} \cmidrule(lr){4-5} \cmidrule(lr){6-7} \cmidrule(lr){8-9}
$N$ & PSNR & SSIM & PSNR & SSIM & PSNR & SSIM & PSNR & SSIM \\
\midrule
1 & 46.29 $\pm$ 0.06 & 0.9904 $\pm$ 0.0001 & 44.91 $\pm$ 0.04 & 0.9848 $\pm$ 0.0003 & 38.20 $\pm$ 1.34 & 0.9652 $\pm$ 0.0098 & 37.91 $\pm$ 0.47 & 0.9597 $\pm$ 0.0036 \\
2 & 46.32 $\pm$ 0.02 & 0.9905 $\pm$ 0.0001 & 44.91 $\pm$ 0.04 & 0.9848 $\pm$ 0.0002 & 38.87 $\pm$ 0.39 & 0.9698 $\pm$ 0.0012 & 38.26 $\pm$ 0.13 & 0.9619 $\pm$ 0.0006 \\
4 & 46.33 $\pm$ 0.02 & 0.9905 $\pm$ 0.0000 & 44.91 $\pm$ 0.03 & 0.9848 $\pm$ 0.0002 & 38.90 $\pm$ 0.32 & 0.9701 $\pm$ 0.0009 & 38.31 $\pm$ 0.10 & 0.9620 $\pm$ 0.0002 \\
8 & 46.34 $\pm$ 0.01 & 0.9905 $\pm$ 0.0000 & 44.91 $\pm$ 0.04 & 0.9848 $\pm$ 0.0002 & 39.03 $\pm$ 0.22 & 0.9704 $\pm$ 0.0006 & 38.34 $\pm$ 0.08 & 0.9621 $\pm$ 0.0006 \\
16 & 46.35 $\pm$ 0.01 & 0.9905 $\pm$ 0.0000 & 44.91 $\pm$ 0.02 & 0.9848 $\pm$ 0.0001 & 39.09 $\pm$ 0.12 & 0.9706 $\pm$ 0.0002 & 38.32 $\pm$ 0.04 & 0.9622 $\pm$ 0.0002 \\
\bottomrule
\end{tabular}
}
\end{table*}

\IfFileExists{cvpr/sec/X_qualitative.tex}{

\section{Additional Qualitative Results}

\label{sec:suppl_qualitative}

The following figures show reconstructions for the individual tasks. The images are selected by the largest PSNR advantage of our methods over the best baseline.

Each figure compares all methods on test images (rows): the first column is the ground truth, the second column the degraded input (for MRI and CT the initial reconstruction $\bx_0$), followed by the baselines RAM, RAM\,2, GS-PnP, DPIR and DiffPIR and by our TDV and GS-TDV. The inpainting, super-resolution and deblurring results (\cref{fig:qual_inpainting,fig:qual_sr4,fig:qual_sr2,fig:qual_gauss_medium,fig:qual_gauss_hard,fig:qual_motion_medium,fig:qual_motion_hard}) show images of Urban100, CBSD68 and LSDIR. \Cref{fig:qual_mri_x4,fig:qual_mri_x8} show multi-coil MRI with $\times4$ and $\times8$ acceleration on fastMRI brain slices of different contrasts, and \cref{fig:qual_ct,fig:qual_ct_logpoisson} show CT with Gaussian and log-Poisson noise on LoDoPaB images; TDV is applied zero-shot to both. \Cref{fig:qual_ptychography_07_20,fig:qual_ptychography_07_30,fig:qual_ptychography_11_20,fig:qual_ptychography_11_30} show ptychography (amplitude and phase of complex-valued CBSD68 images) for the two probe sizes and noise levels; there, the baselines are Sim.\ PIE, PnP-HQS, RAM and RAM\,2. The images in the main paper are not repeated here.

\newlength{\qtw}

\newlength{\qtwmax}


\definecolor{psnrfg}{HTML}{FFFFFF}

\definecolor{psnrbg}{HTML}{000000}

\tikzset{psnrlabel/.style={inner sep=1pt, font=\tiny, text=psnrfg, fill=psnrbg, fill opacity=0.55, text opacity=1}}

\begin{figure*}[t!]
\centering
\includegraphics{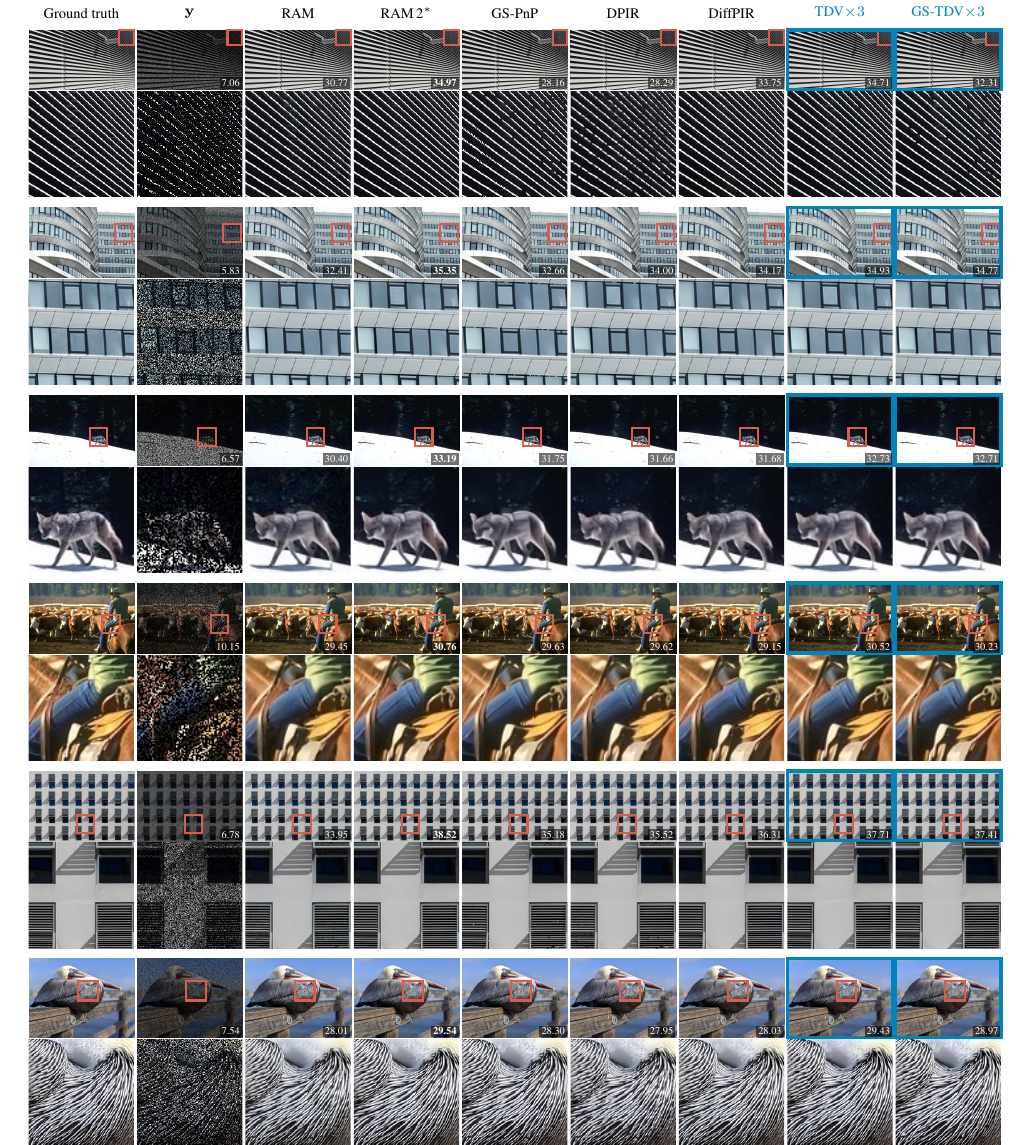}
\caption{Inpainting: Reconstructions of six test images (rows) by all methods, with the ground truth in the first column and our methods in the last two. PSNR (dB) in the lower right corner of each image, best value in bold; our methods are framed in blue. The zoomed region (red box) is shown below each image. $\by$ is the degraded measurement (missing pixels in black).}
\label{fig:qual_inpainting}
\end{figure*}

\begin{figure*}[t!]
\centering
\includegraphics{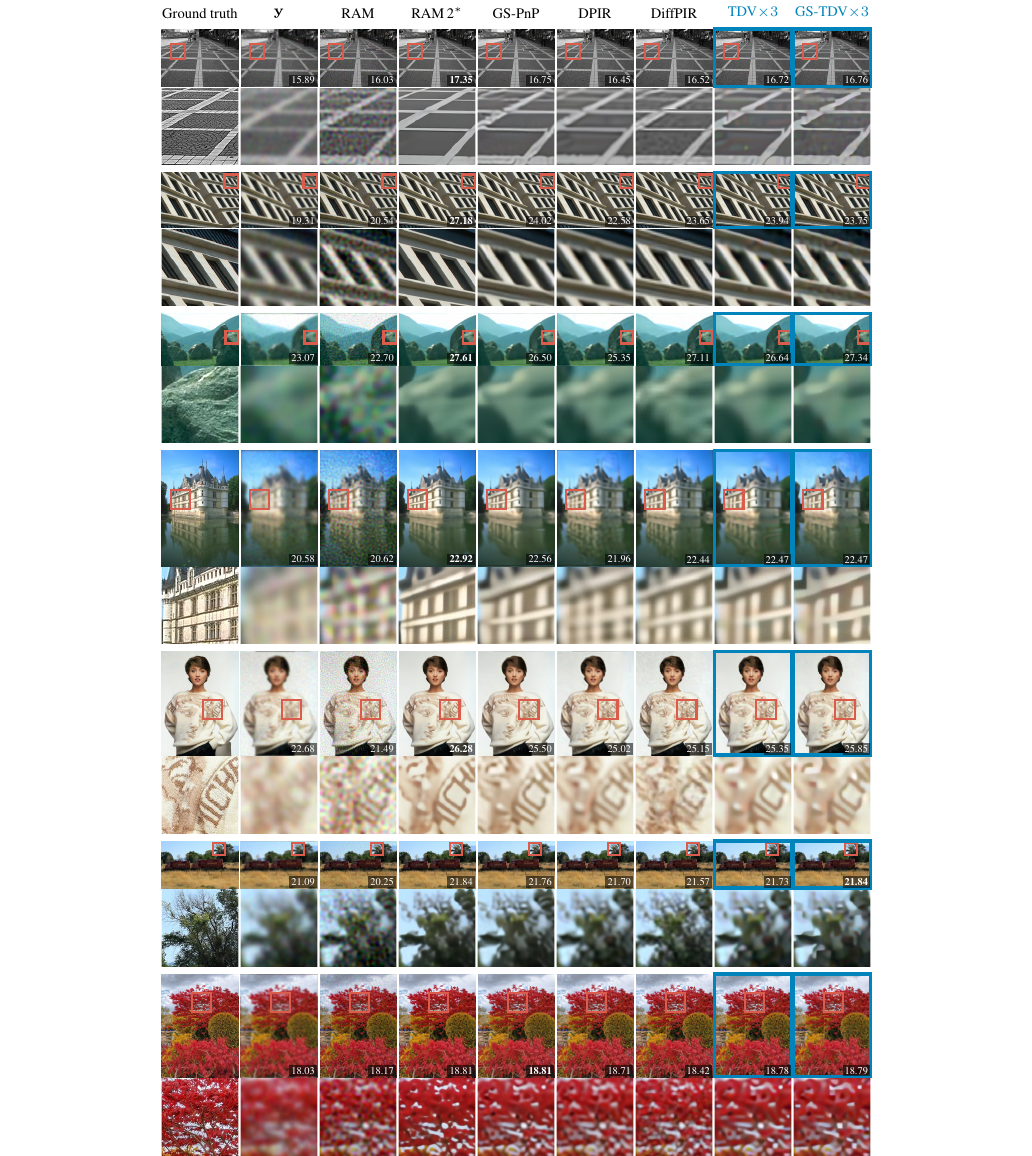}
\caption{Super-resolution $\times4$: Reconstructions of seven test images (rows) by all methods, with the ground truth in the first column and our methods in the last two. PSNR (dB) in the lower right corner of each image, best value in bold; our methods are framed in blue. The zoomed region (red box) is shown below each image. $\by$ is the degraded measurement (upsampled to the target resolution).}
\label{fig:qual_sr4}
\end{figure*}

\begin{figure*}[t!]
\centering
\includegraphics{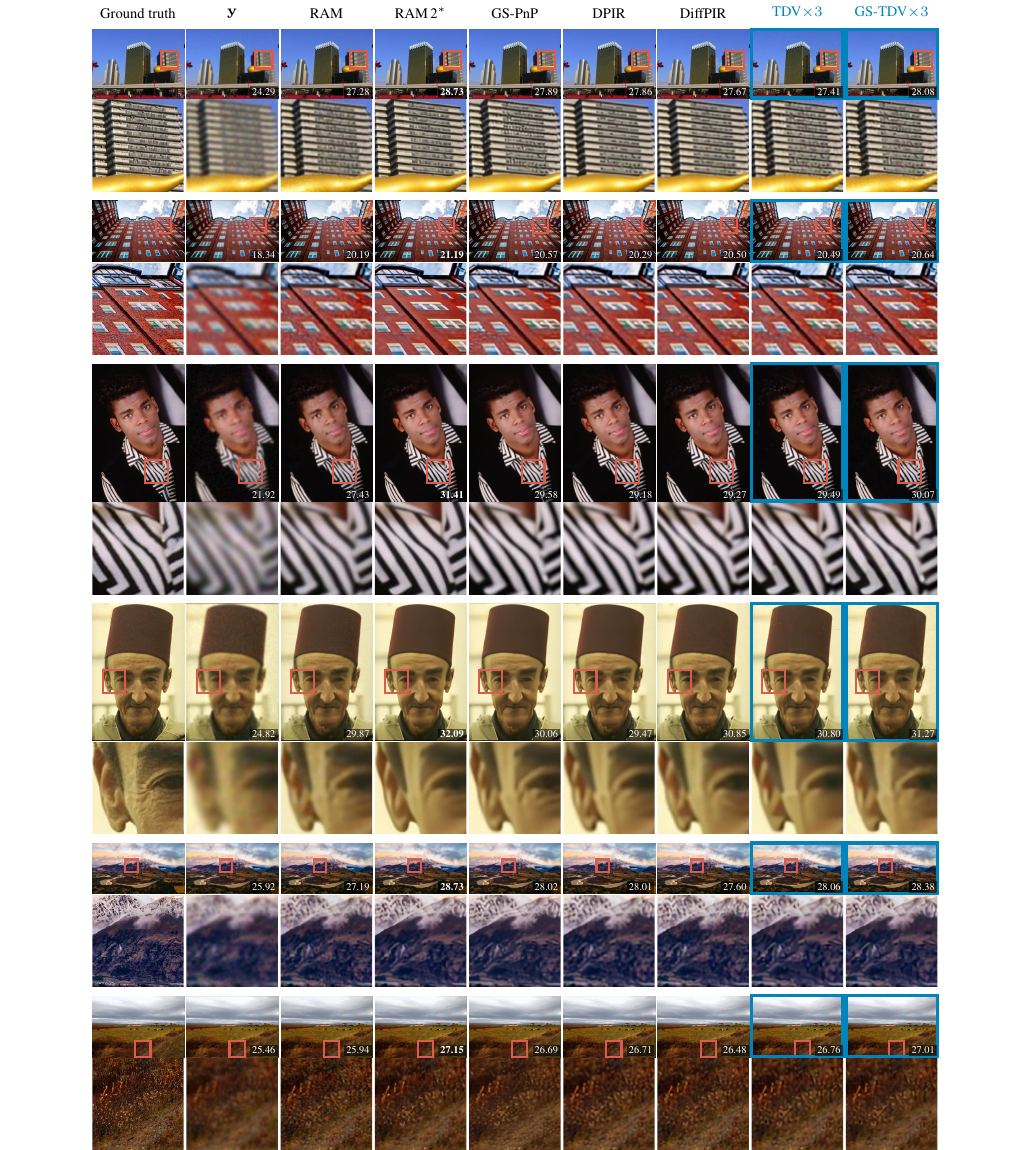}
\caption{Super-resolution $\times2$: Reconstructions of six test images (rows) by all methods, with the ground truth in the first column and our methods in the last two. PSNR (dB) in the lower right corner of each image, best value in bold; our methods are framed in blue. The zoomed region (red box) is shown below each image. $\by$ is the degraded measurement (upsampled to the target resolution).}
\label{fig:qual_sr2}
\end{figure*}

\begin{figure*}[t!]
\centering
\includegraphics{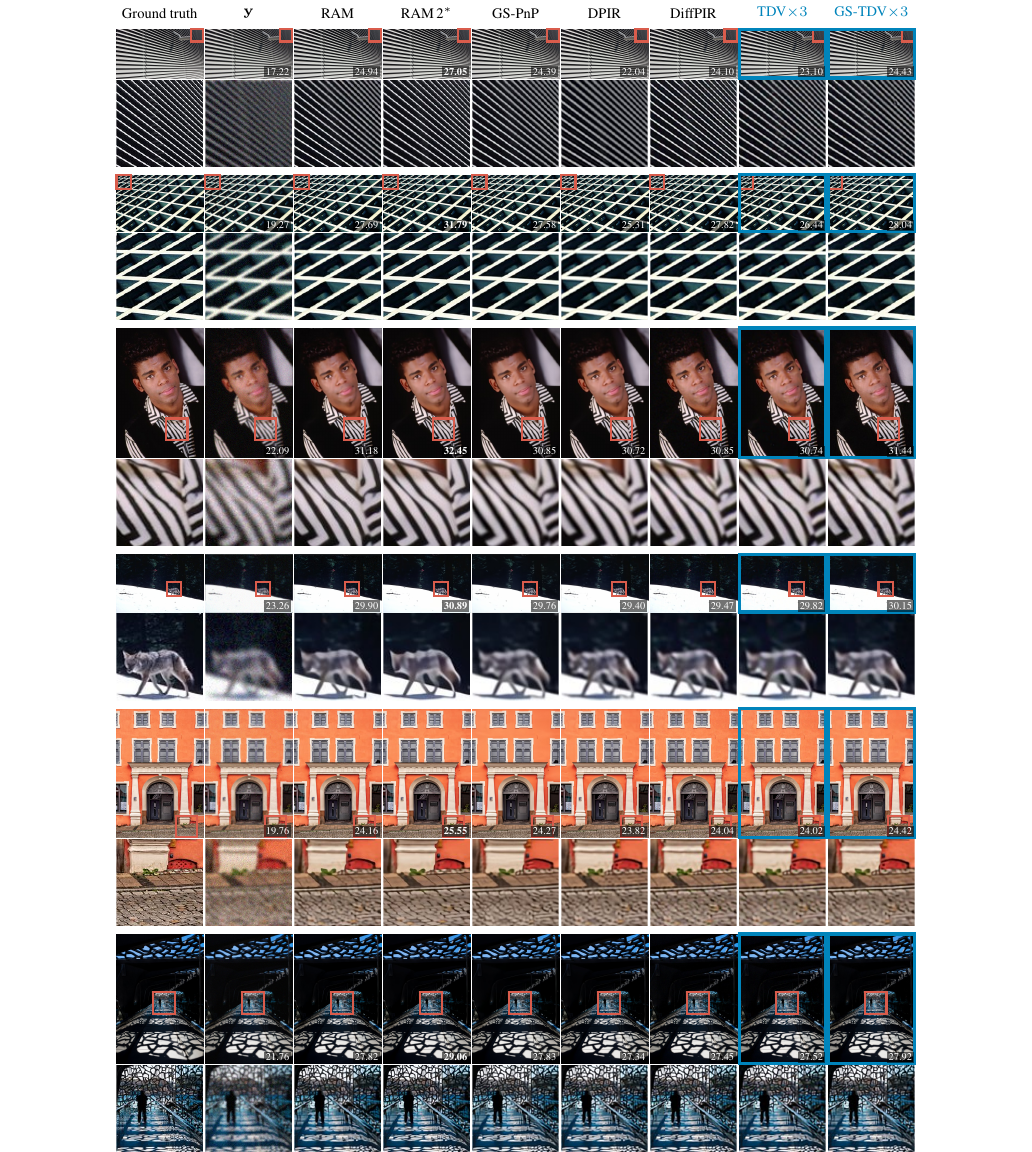}
\caption{Gaussian deblurring (medium): Reconstructions of six test images (rows) by all methods, with the ground truth in the first column and our methods in the last two. PSNR (dB) in the lower right corner of each image, best value in bold; our methods are framed in blue. The zoomed region (red box) is shown below each image. $\by$ is the degraded measurement.}
\label{fig:qual_gauss_medium}
\end{figure*}

\begin{figure*}[t!]
\centering
\includegraphics{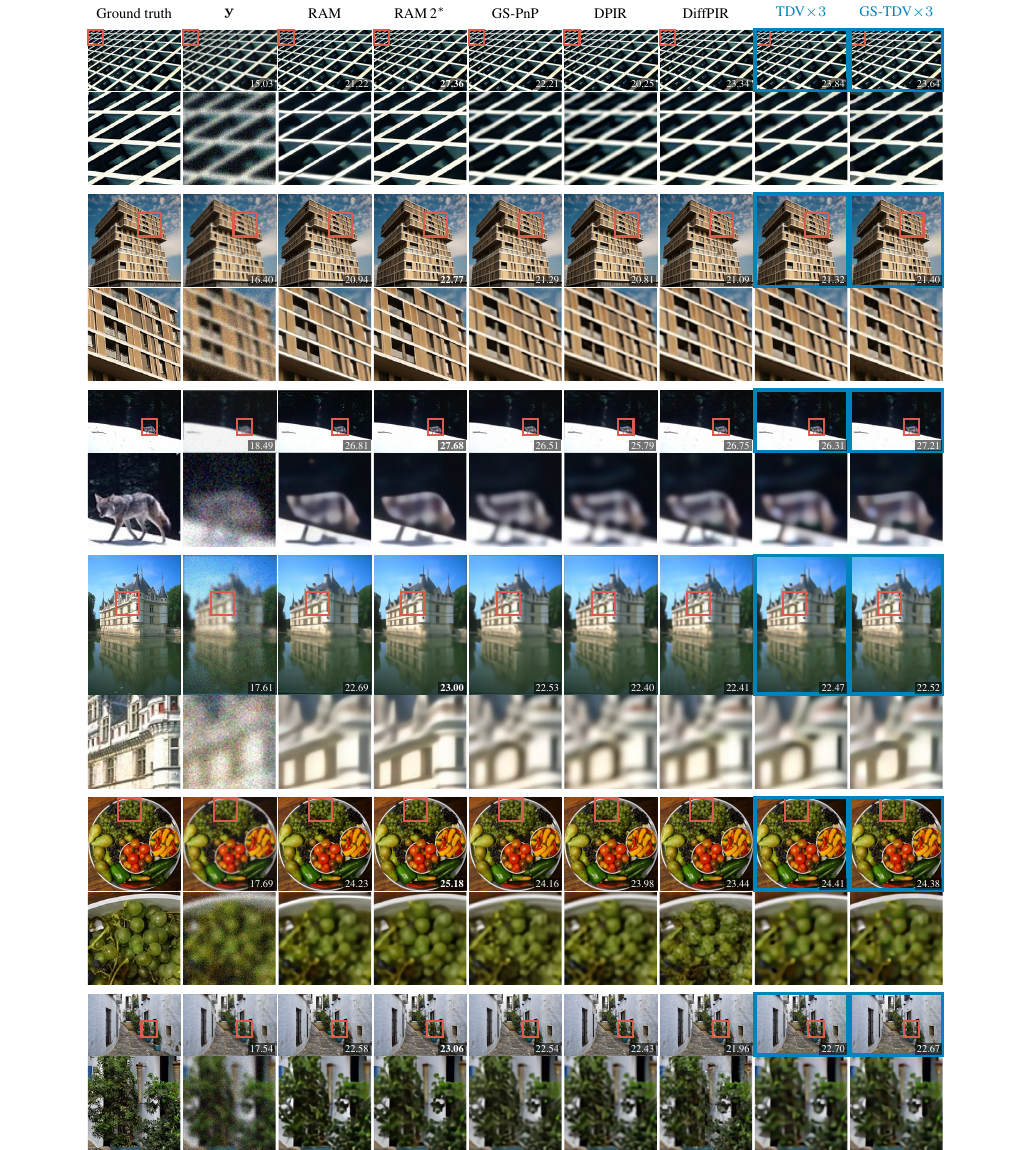}
\caption{Gaussian deblurring (hard): Reconstructions of six test images (rows) by all methods, with the ground truth in the first column and our methods in the last two. PSNR (dB) in the lower right corner of each image, best value in bold; our methods are framed in blue. The zoomed region (red box) is shown below each image. $\by$ is the degraded measurement.}
\label{fig:qual_gauss_hard}
\end{figure*}

\begin{figure*}[t!]
\centering
\includegraphics{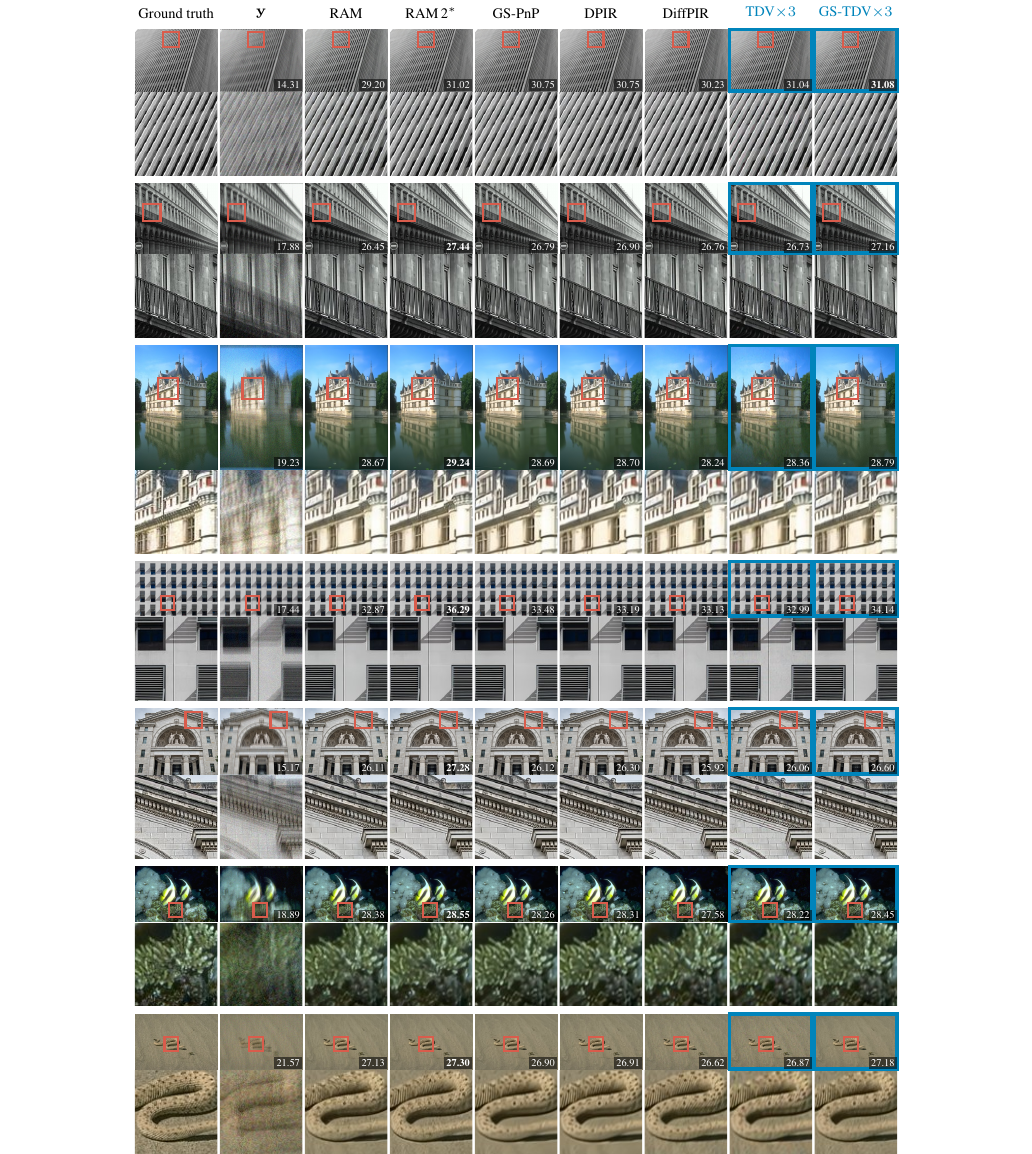}
\caption{Motion deblurring (medium): Reconstructions of seven test images (rows) by all methods, with the ground truth in the first column and our methods in the last two. PSNR (dB) in the lower right corner of each image, best value in bold; our methods are framed in blue. The zoomed region (red box) is shown below each image. $\by$ is the degraded measurement.}
\label{fig:qual_motion_medium}
\end{figure*}

\begin{figure*}[t!]
\centering
\includegraphics{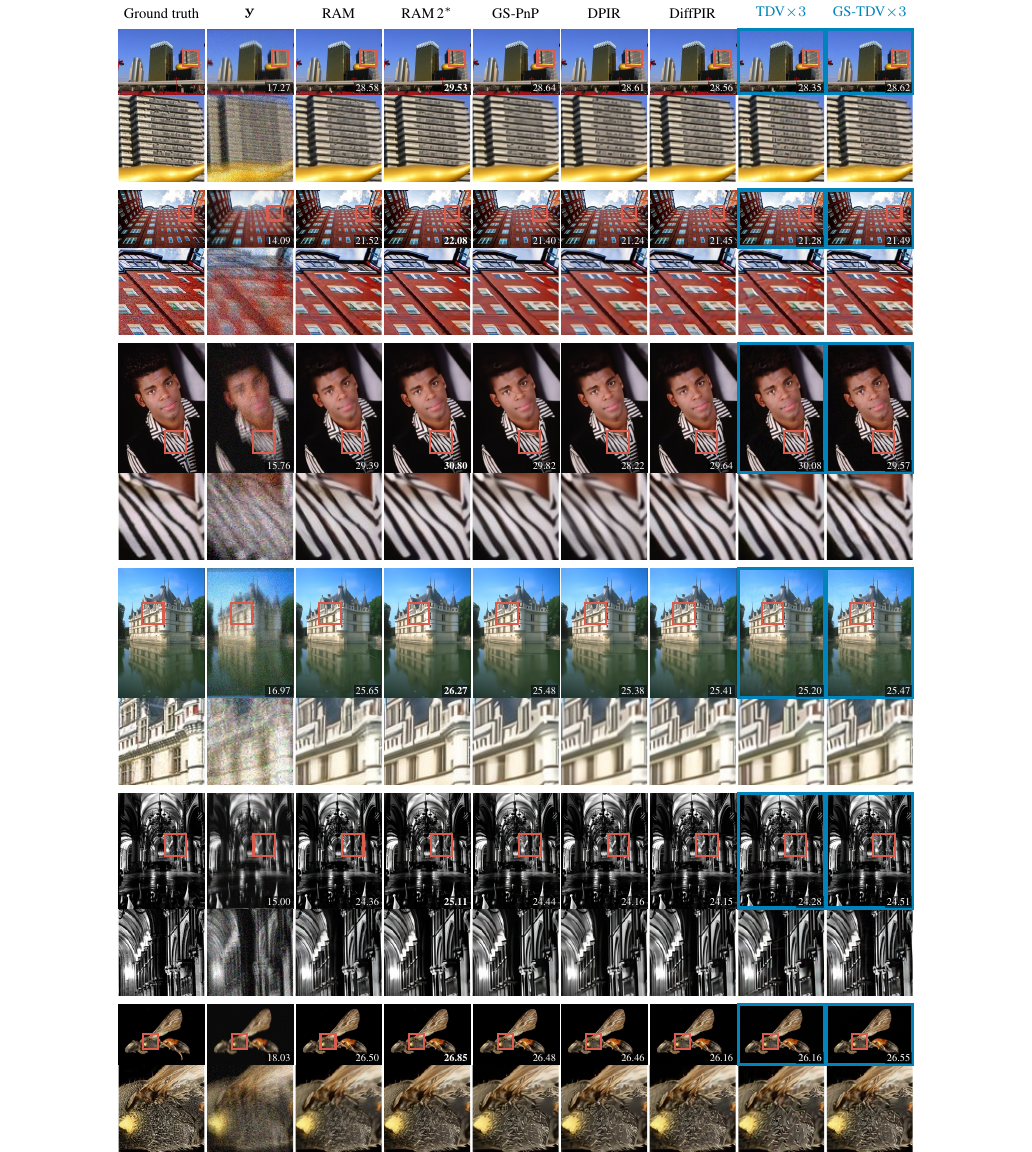}
\caption{Motion deblurring (hard): Reconstructions of six test images (rows) by all methods, with the ground truth in the first column and our methods in the last two. PSNR (dB) in the lower right corner of each image, best value in bold; our methods are framed in blue. The zoomed region (red box) is shown below each image. $\by$ is the degraded measurement.}
\label{fig:qual_motion_hard}
\end{figure*}

\begin{figure*}[t!]
\centering
\includegraphics{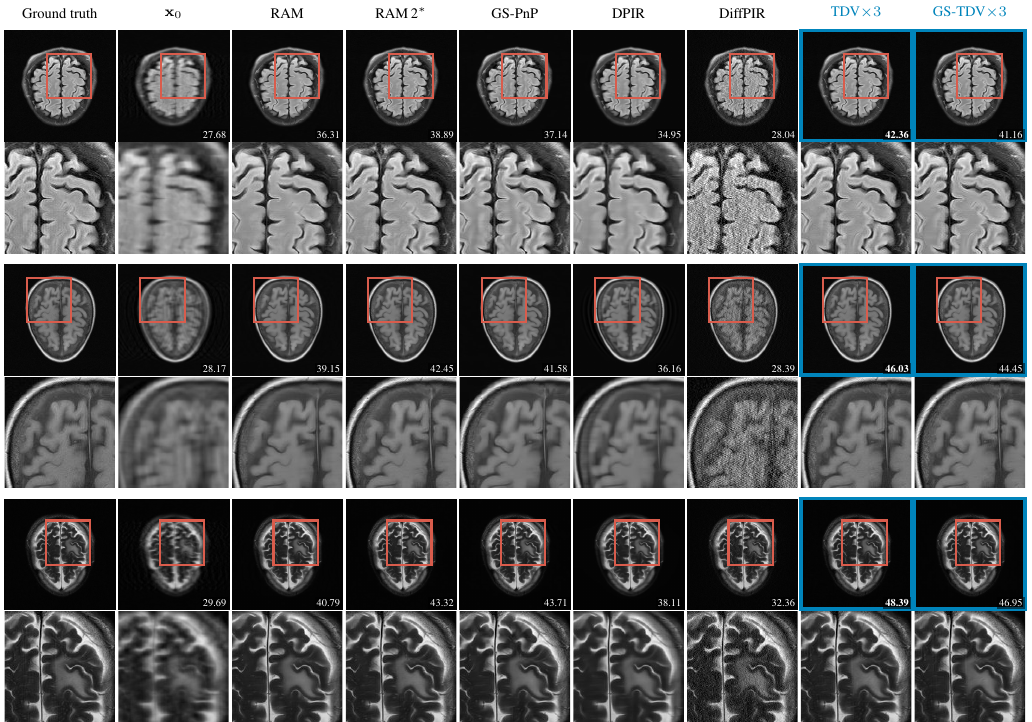}
\caption{Multi-coil MRI $\times4$: Reconstructions of three test images (rows) by all methods, with the ground truth in the first column and our methods in the last two. PSNR (dB) in the lower right corner of each image, best value in bold; our methods are framed in blue. The zoomed region (red box) is shown below each image. Magnitude images (center crop of the field of view), min-max normalized by the ground-truth range. The second column shows the initial reconstruction $\bx_0=\argmin_{\bx}\|\bH\bx-\by\|_2^2+\|\nabla\bx\|_2^2$ (regularized least squares, 100 conjugate-gradient iterations), which is the initialization of all methods. Rows (top to bottom): FLAIR, T1, T2.}
\label{fig:qual_mri_x4}
\end{figure*}

\begin{figure*}[t!]
\centering
\includegraphics{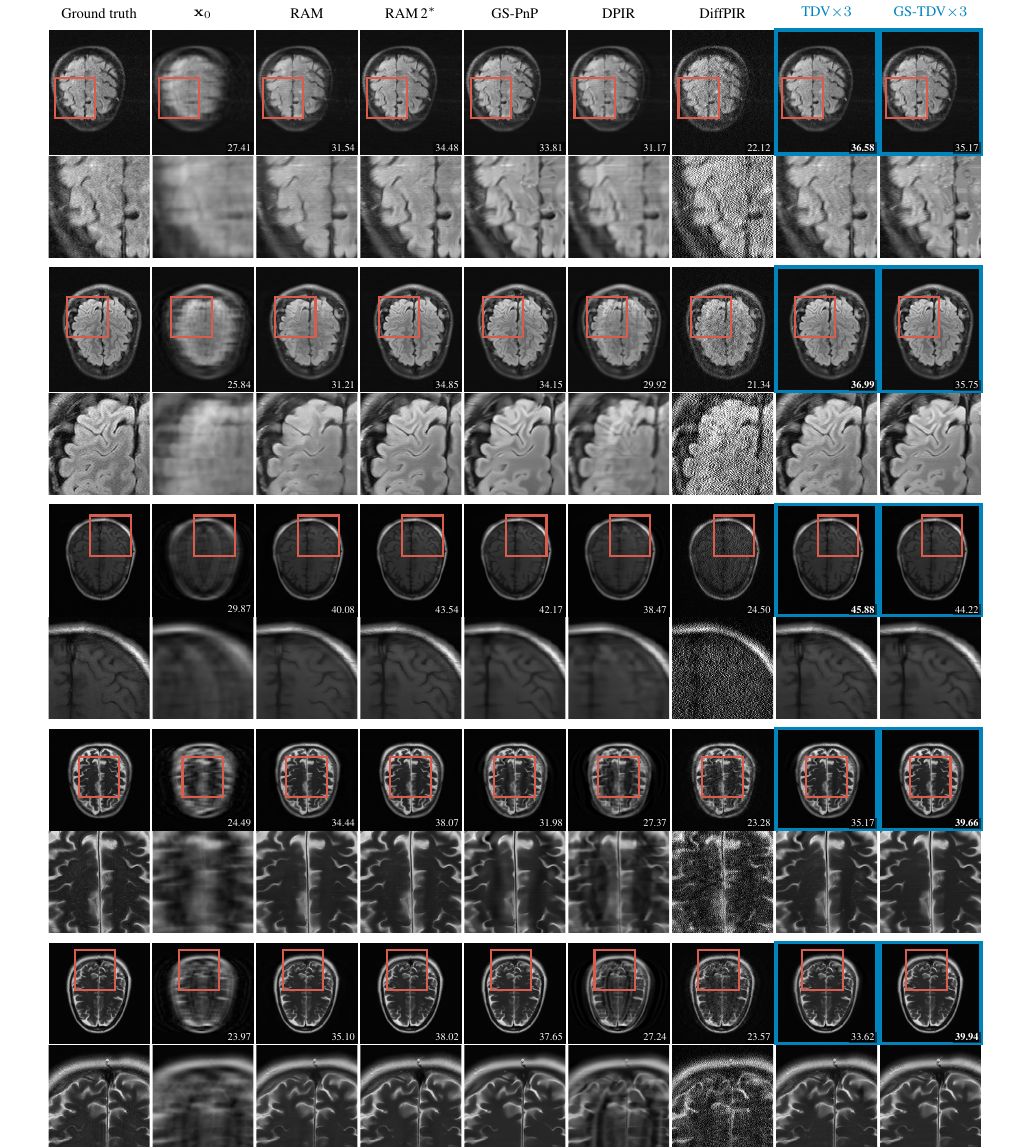}
\caption{Multi-coil MRI $\times8$: Reconstructions of five test images (rows) by all methods, with the ground truth in the first column and our methods in the last two. PSNR (dB) in the lower right corner of each image, best value in bold; our methods are framed in blue. The zoomed region (red box) is shown below each image. Magnitude images (center crop of the field of view), min-max normalized by the ground-truth range. The second column shows the initial reconstruction $\bx_0=\argmin_{\bx}\|\bH\bx-\by\|_2^2+\|\nabla\bx\|_2^2$ (regularized least squares, 100 conjugate-gradient iterations), which is the initialization of all methods. Rows (top to bottom): FLAIR, FLAIR, T1, T2, T2.}
\label{fig:qual_mri_x8}
\end{figure*}

\begin{figure*}[t!]
\centering
\includegraphics{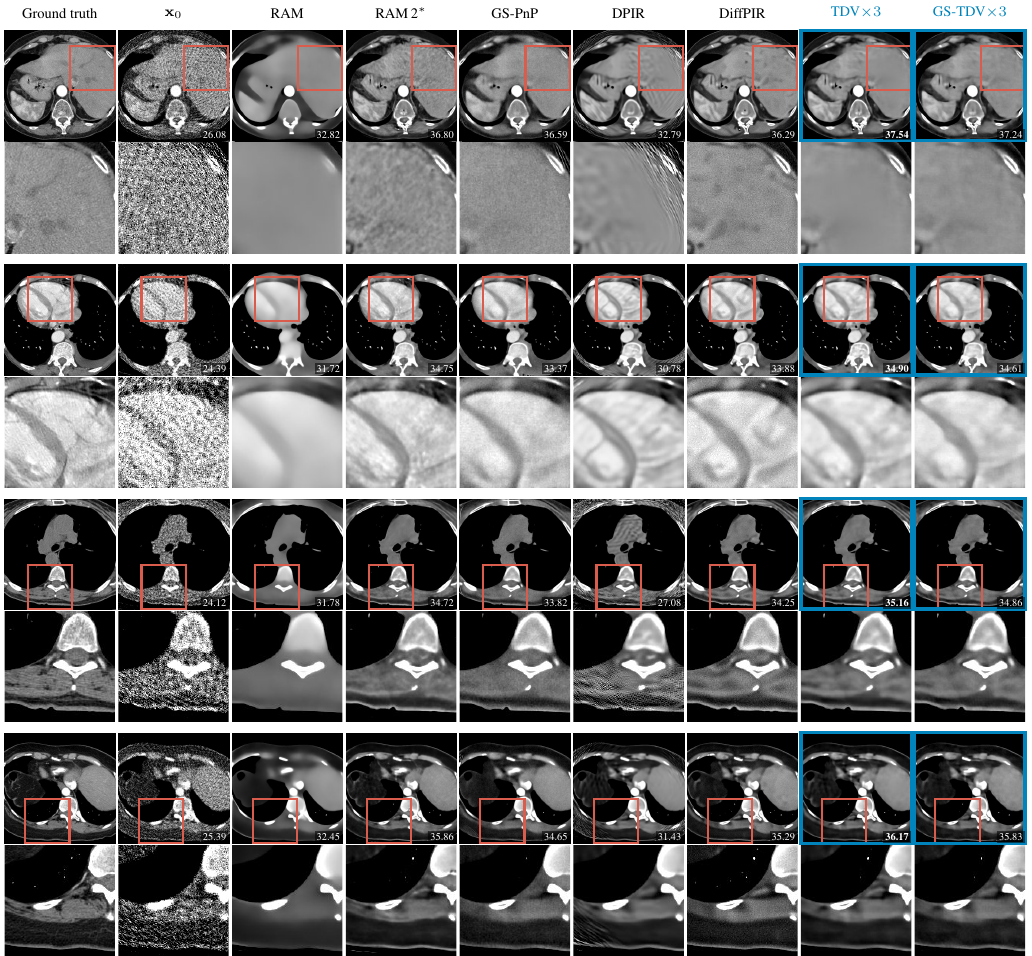}
\caption{CT (60 views, Gaussian noise): Reconstructions of four test images (rows) by all methods, with the ground truth in the first column and our methods in the last two. PSNR (dB) in the lower right corner of each image, best value in bold; our methods are framed in blue. The zoomed region (red box) is shown below each image. Liver window (60$\pm$200\,HU). The second column shows the initial reconstruction $\bx_0=\argmin_{\bx}\|\bH\bx-\by\|_2^2$ (least squares, pseudoinverse, 50 conjugate-gradient iterations), which is the initialization of all methods.}
\label{fig:qual_ct}
\end{figure*}

\begin{figure*}[t!]
\centering
\includegraphics{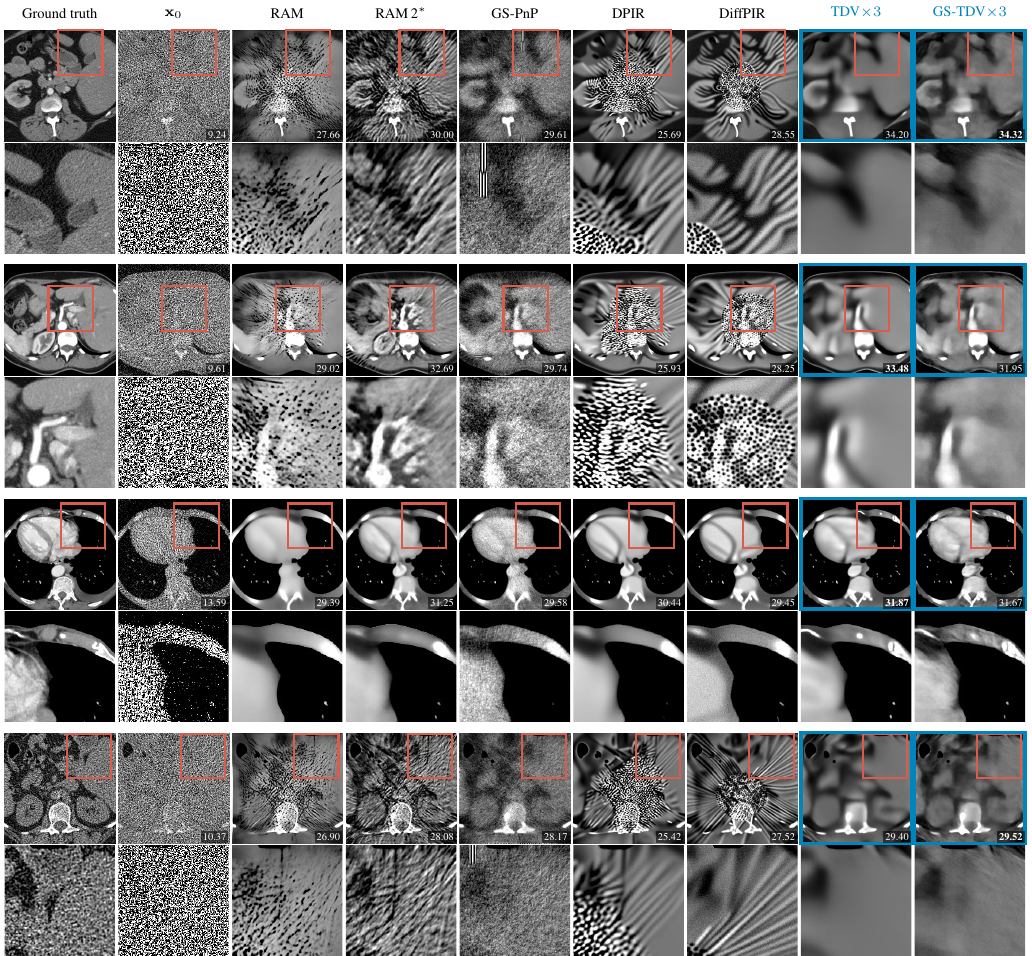}
\caption{CT (128 views, log-Poisson noise): Reconstructions of four test images (rows) by all methods, with the ground truth in the first column and our methods in the last two. PSNR (dB) in the lower right corner of each image, best value in bold; our methods are framed in blue. The zoomed region (red box) is shown below each image. Liver window (60$\pm$200\,HU). The second column shows the initial reconstruction $\bx_0=\argmin_{\bx}\|\bH\bx-\by\|_2^2$ (least squares, pseudoinverse, 50 conjugate-gradient iterations), which is the initialization of all methods.}
\label{fig:qual_ct_logpoisson}
\end{figure*}

\begin{figure*}[t!]
\centering
\includegraphics{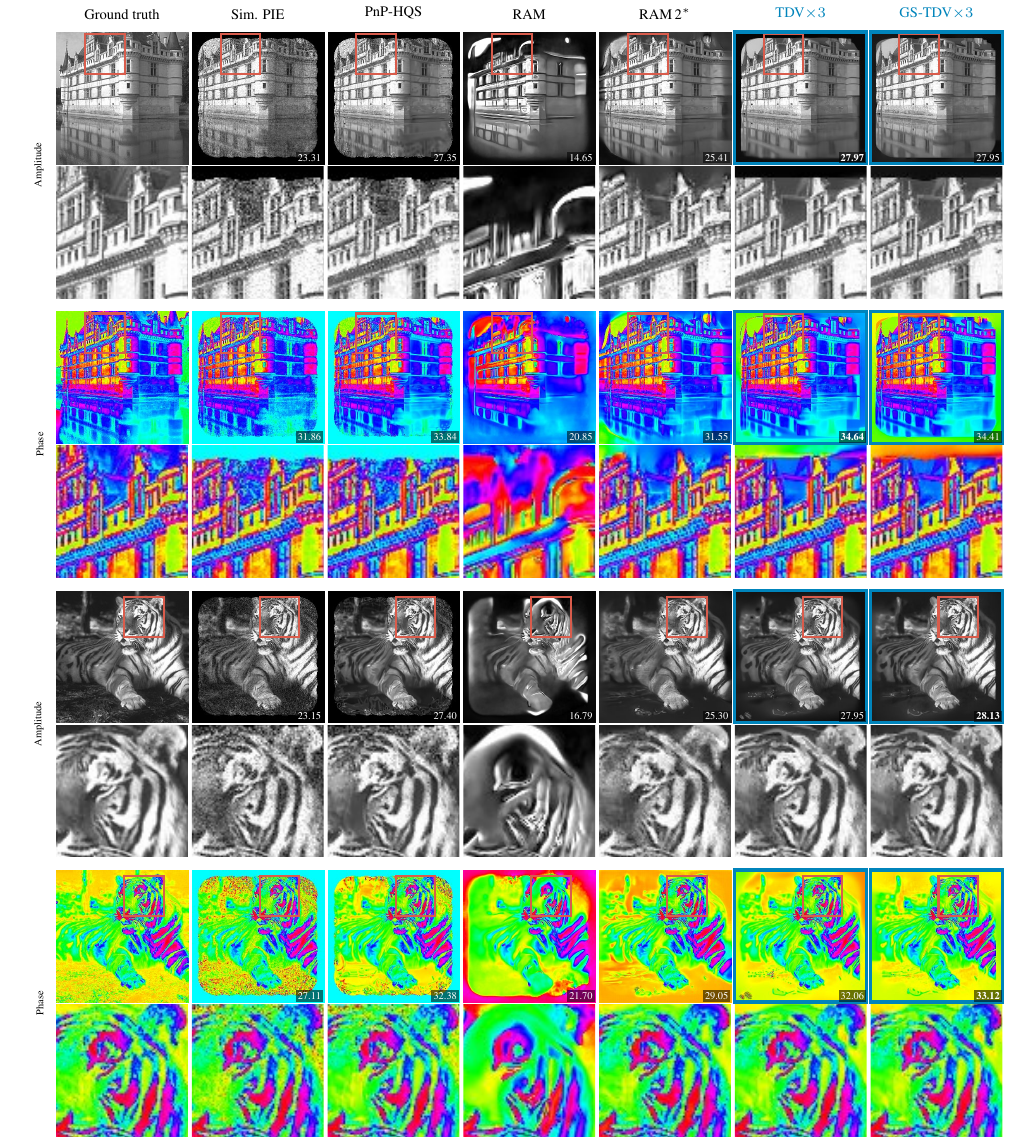}
\caption{Ptychography ($7\times7$ probes, $\alpha=20$): Amplitude and phase reconstructions of two test images by all methods, with the ground truth in the first column and our methods in the last two. PSNR (dB) in the lower right corner of each image, best value in bold; our methods are framed in blue. The zoomed region (red box) is shown below each image. Amplitude and phase of the complex-valued reconstruction (phase in $[-\pi,\pi]$ shown with a cyclic hue colormap); the PSNR in each row refers to the amplitude resp. the phase, which is computed after aligning the global phase of each reconstruction to the ground truth.}
\label{fig:qual_ptychography_07_20}
\end{figure*}

\begin{figure*}[t!]
\centering
\includegraphics{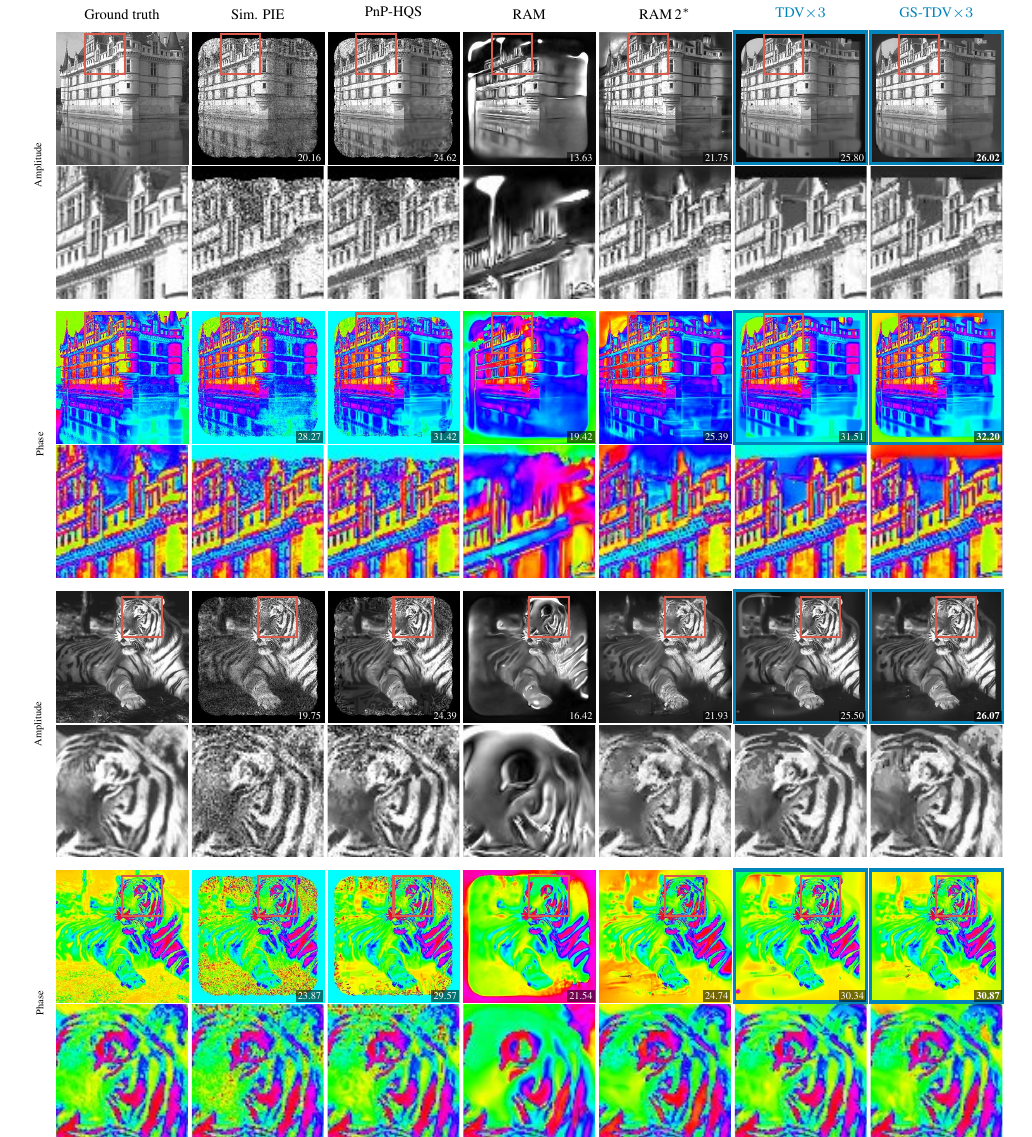}
\caption{Ptychography ($7\times7$ probes, $\alpha=30$): Amplitude and phase reconstructions of two test images by all methods, with the ground truth in the first column and our methods in the last two. PSNR (dB) in the lower right corner of each image, best value in bold; our methods are framed in blue. The zoomed region (red box) is shown below each image. Amplitude and phase of the complex-valued reconstruction (phase in $[-\pi,\pi]$ shown with a cyclic hue colormap); the PSNR in each row refers to the amplitude resp. the phase, which is computed after aligning the global phase of each reconstruction to the ground truth.}
\label{fig:qual_ptychography_07_30}
\end{figure*}

\begin{figure*}[t!]
\centering
\includegraphics{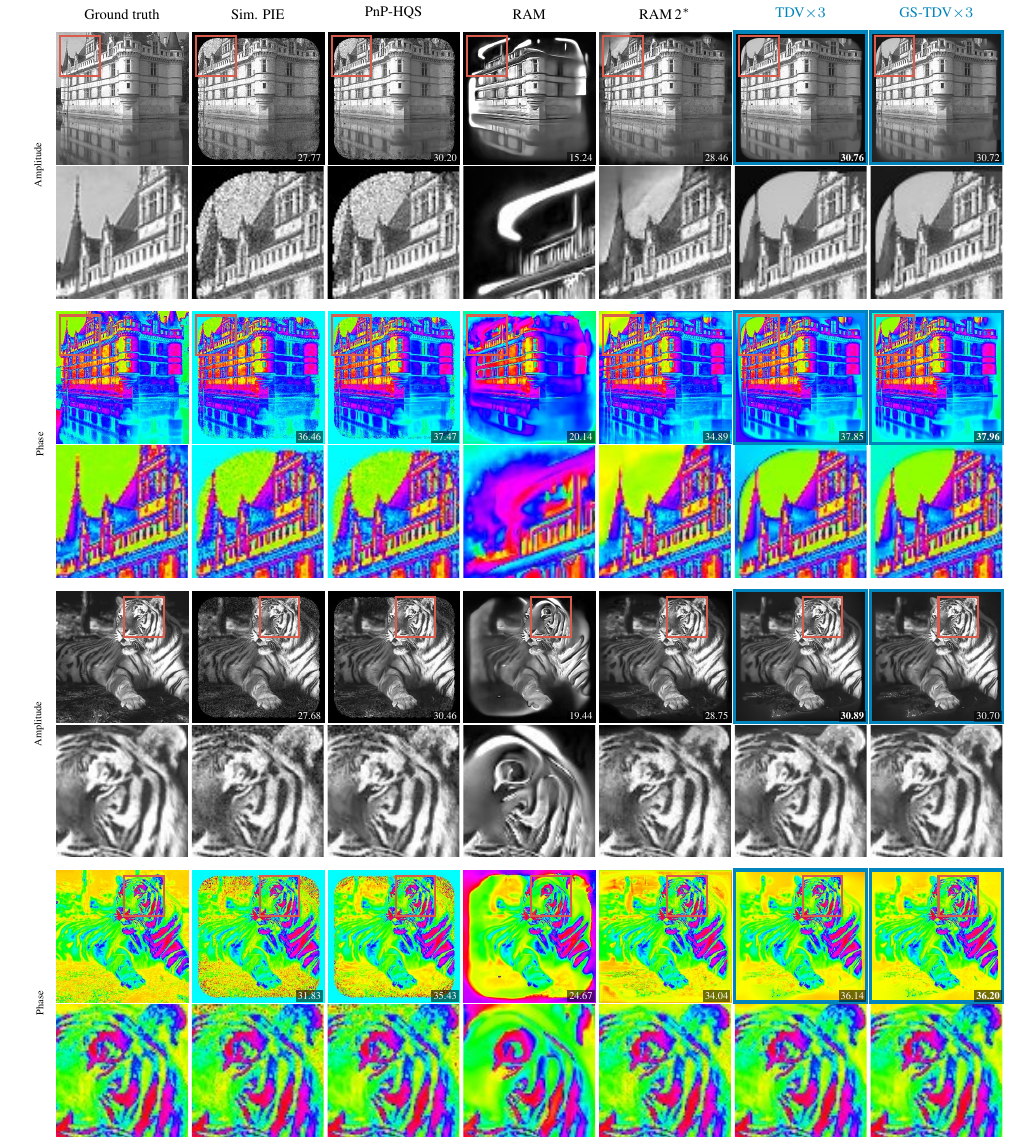}
\caption{Ptychography ($11\times11$ probes, $\alpha=20$): Amplitude and phase reconstructions of two test images by all methods, with the ground truth in the first column and our methods in the last two. PSNR (dB) in the lower right corner of each image, best value in bold; our methods are framed in blue. The zoomed region (red box) is shown below each image. Amplitude and phase of the complex-valued reconstruction (phase in $[-\pi,\pi]$ shown with a cyclic hue colormap); the PSNR in each row refers to the amplitude resp. the phase, which is computed after aligning the global phase of each reconstruction to the ground truth.}
\label{fig:qual_ptychography_11_20}
\end{figure*}

\begin{figure*}[t!]
\centering
\includegraphics{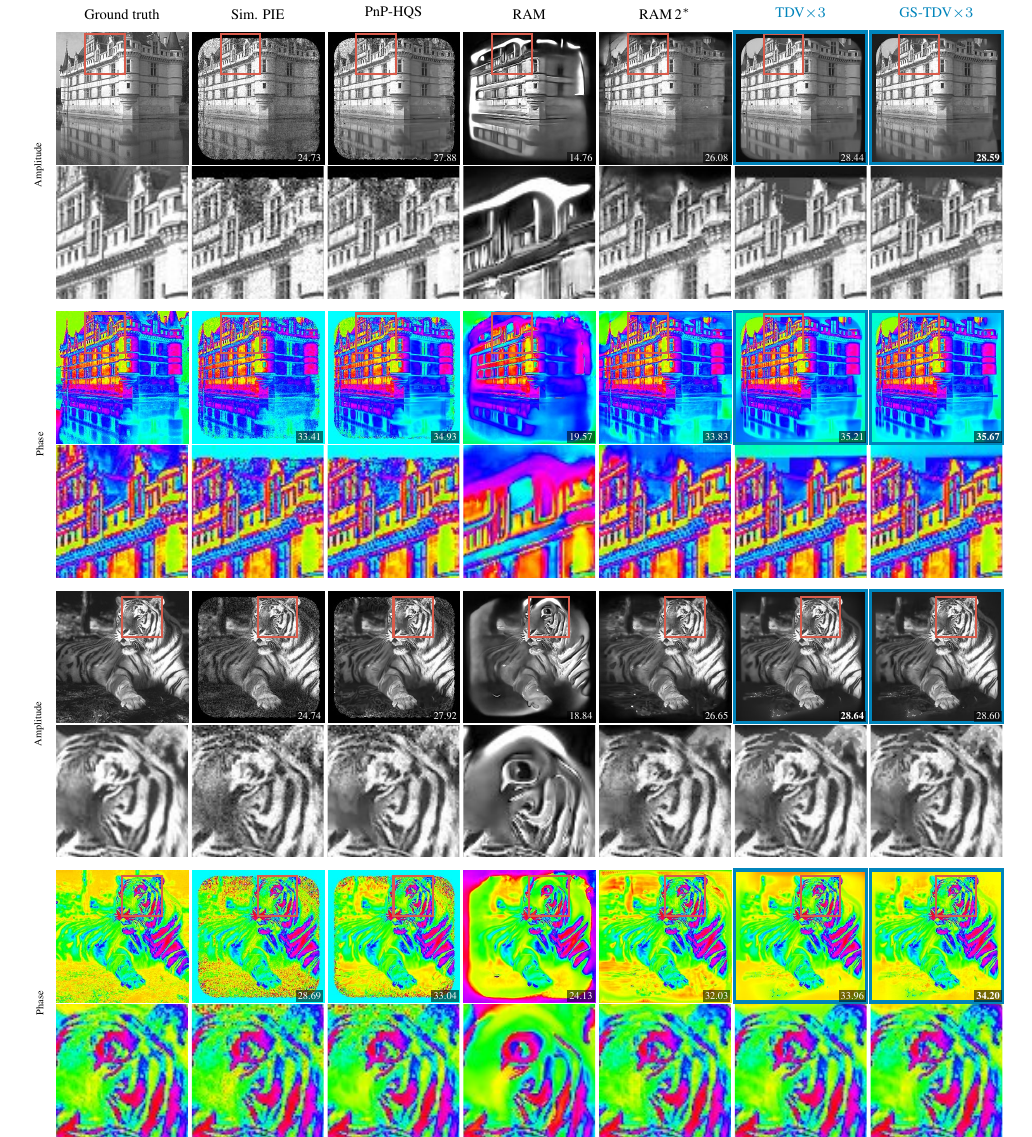}
\caption{Ptychography ($11\times11$ probes, $\alpha=30$): Amplitude and phase reconstructions of two test images by all methods, with the ground truth in the first column and our methods in the last two. PSNR (dB) in the lower right corner of each image, best value in bold; our methods are framed in blue. The zoomed region (red box) is shown below each image. Amplitude and phase of the complex-valued reconstruction (phase in $[-\pi,\pi]$ shown with a cyclic hue colormap); the PSNR in each row refers to the amplitude resp. the phase, which is computed after aligning the global phase of each reconstruction to the ground truth.}
\label{fig:qual_ptychography_11_30}
\end{figure*}
}{}


\section{Result Tables}
\label{sec:tables}

This section lists the numerical results behind the main paper. \Cref{tab:model_parameters} gives the number of trainable parameters of all models. \Cref{tab:color_all,tab:gray_all} report the mean PSNR (dB) and LPIPS of the color and grayscale networks on the individual test sets, for Gaussian and motion deblurring at three difficulty levels as well as for inpainting and super-resolution ($\times2$, $\times4$). \Cref{tab:runtime_cbsd68} lists the reconstruction runtimes (mean $\pm$ standard deviation in seconds per image) of the grayscale models on BSD68 and Urban100.


\begin{table*}[ht]
\caption{Color results for Gaussian deblurring, motion deblurring, and inpainting / super-resolution (Mean PSNR in dB and LPIPS). Best values are \textbf{bolded} and second-best are \underline{underlined}.}
\label{tab:color_all}
\small
\setlength{\tabcolsep}{3pt}
\resizebox{\textwidth}{!}{%
\begin{tabular}{l|cccccc|cccccc|cccccc}
\toprule
  & \multicolumn{6}{c}{LSDIR} & \multicolumn{6}{c}{CBSD68} & \multicolumn{6}{c}{Urban100} \\
\cmidrule(lr){2-7} \cmidrule(lr){8-13} \cmidrule(lr){14-19}
\midrule
\multicolumn{19}{l}{\textit{Gaussian deblurring}} \\
  & \multicolumn{2}{c}{Easy} & \multicolumn{2}{c}{Medium} & \multicolumn{2}{c}{Hard} & \multicolumn{2}{c}{Easy} & \multicolumn{2}{c}{Medium} & \multicolumn{2}{c}{Hard} & \multicolumn{2}{c}{Easy} & \multicolumn{2}{c}{Medium} & \multicolumn{2}{c}{Hard} \\
\cmidrule(lr){2-3} \cmidrule(lr){4-5} \cmidrule(lr){6-7} \cmidrule(lr){8-9} \cmidrule(lr){10-11} \cmidrule(lr){12-13} \cmidrule(lr){14-15} \cmidrule(lr){16-17} \cmidrule(lr){18-19}
Model & PSNR & LPIPS & PSNR & LPIPS & PSNR & LPIPS & PSNR & LPIPS & PSNR & LPIPS & PSNR & LPIPS & PSNR & LPIPS & PSNR & LPIPS & PSNR & LPIPS \\
\midrule
TDV$\times3$ & 31.40 & 0.0772 & 24.52 & 0.4194 & 21.78 & 0.5892 & 32.51 & 0.0701 & 25.94 & 0.4495 & 23.21 & 0.6407 & 31.73 & 0.0480 & 24.02 & 0.3721 & \underline{20.81} & 0.5465 \\
TDV$\times4$ & 31.33 & 0.0849 & 24.49 & 0.4426 & 21.75 & 0.6192 & 32.46 & 0.0685 & 25.87 & 0.4635 & 23.22 & 0.6271 & 31.67 & 0.0557 & 24.04 & 0.3726 & 20.78 & 0.5593 \\
GS-TDV$\times3$ & 31.88 & \underline{0.0400} & 24.73 & 0.3629 & 21.81 & 0.5649 & \underline{33.00} & \textbf{0.0490} & 26.10 & 0.4082 & 23.29 & \underline{0.6074} & \textbf{32.37} & \underline{0.0285} & 24.32 & 0.3052 & 20.77 & 0.5452 \\
GS-TDV$\times4$ & \textbf{31.92} & \textbf{0.0347} & \underline{24.77} & \underline{0.3588} & \underline{21.86} & 0.5674 & \textbf{33.07} & \underline{0.0517} & \underline{26.13} & \underline{0.4064} & \underline{23.34} & 0.6192 & \underline{32.22} & \textbf{0.0275} & \underline{24.39} & \underline{0.2998} & \underline{20.81} & 0.5359 \\
RAM & 31.67 & 0.0504 & \textbf{24.90} & \textbf{0.3065} & \textbf{21.91} & \textbf{0.4823} & 32.70 & 0.0622 & \textbf{26.20} & \textbf{0.3609} & \textbf{23.40} & \textbf{0.5454} & 31.57 & 0.0370 & \textbf{24.46} & \textbf{0.2443} & \textbf{20.94} & \textbf{0.4245} \\
GSPnP & \underline{31.91} & 0.0655 & 24.68 & 0.3660 & 21.83 & 0.5502 & 32.38 & 0.0759 & 26.03 & 0.4142 & 23.25 & 0.6101 & 31.93 & 0.0450 & 24.32 & 0.3010 & \underline{20.81} & \underline{0.5275} \\
DPIR & \underline{31.91} & 0.0810 & 24.55 & 0.3927 & 21.71 & 0.5865 & 32.68 & 0.1036 & 25.93 & 0.4396 & 23.12 & 0.6406 & 32.19 & 0.0535 & 23.91 & 0.3383 & 20.53 & 0.5738 \\
DiffPIR & 31.45 & 0.0534 & 24.46 & 0.3962 & 21.37 & \underline{0.5047} & 31.98 & 0.0641 & 25.73 & 0.4318 & 23.10 & 0.6290 & 32.06 & 0.0354 & 24.31 & 0.3083 & \textbf{20.94} & 0.5483 \\
\midrule
RAM2$^\ast$ & 32.72 & 0.0428 & 25.58 & 0.2729 & 22.42 & 0.4454 & 33.30 & 0.0579 & 26.52 & 0.3446 & 23.65 & 0.5249 & 33.10 & 0.0322 & 25.65 & 0.1896 & 21.82 & 0.3441 \\
\midrule
\multicolumn{19}{l}{\textit{Motion deblurring}} \\
  & \multicolumn{2}{c}{Easy} & \multicolumn{2}{c}{Medium} & \multicolumn{2}{c}{Hard} & \multicolumn{2}{c}{Easy} & \multicolumn{2}{c}{Medium} & \multicolumn{2}{c}{Hard} & \multicolumn{2}{c}{Easy} & \multicolumn{2}{c}{Medium} & \multicolumn{2}{c}{Hard} \\
\cmidrule(lr){2-3} \cmidrule(lr){4-5} \cmidrule(lr){6-7} \cmidrule(lr){8-9} \cmidrule(lr){10-11} \cmidrule(lr){12-13} \cmidrule(lr){14-15} \cmidrule(lr){16-17} \cmidrule(lr){18-19}
Model & PSNR & LPIPS & PSNR & LPIPS & PSNR & LPIPS & PSNR & LPIPS & PSNR & LPIPS & PSNR & LPIPS & PSNR & LPIPS & PSNR & LPIPS & PSNR & LPIPS \\
\midrule
TDV$\times3$ & 32.73 & 0.0483 & 27.48 & 0.2382 & 24.45 & 0.3960 & 33.34 & 0.0543 & 28.15 & 0.2835 & 25.28 & 0.4587 & 33.66 & \underline{0.0302} & 28.56 & 0.1415 & 25.07 & 0.2841 \\
TDV$\times4$ & 32.76 & 0.0514 & 27.46 & 0.2522 & 24.47 & 0.4066 & 33.35 & 0.0558 & 28.17 & 0.2803 & 25.27 & 0.4627 & 33.74 & 0.0317 & 28.66 & 0.1447 & 25.25 & 0.2849 \\
GS-TDV$\times3$ & 32.45 & \underline{0.0449} & 27.85 & 0.1542 & 24.62 & \underline{0.2828} & 33.57 & \underline{0.0500} & \underline{28.51} & \underline{0.1848} & 25.50 & \underline{0.3363} & 33.44 & 0.0343 & 28.93 & 0.0982 & 25.09 & \underline{0.1943} \\
GS-TDV$\times4$ & \underline{32.80} & \textbf{0.0380} & \underline{27.97} & \textbf{0.1470} & 24.63 & 0.2832 & \textbf{33.63} & \textbf{0.0479} & \textbf{28.55} & \textbf{0.1798} & \underline{25.52} & 0.3418 & \underline{33.81} & 0.0316 & \textbf{29.13} & \textbf{0.0825} & 25.28 & 0.1993 \\
RAM & 32.35 & 0.0600 & 27.79 & \underline{0.1523} & \textbf{24.81} & \textbf{0.2587} & 32.91 & 0.0674 & 28.39 & 0.1898 & \textbf{25.60} & \textbf{0.3134} & 32.67 & 0.0452 & 28.43 & \underline{0.0919} & 25.27 & \textbf{0.1726} \\
GSPnP & 32.76 & 0.0609 & 27.89 & 0.1906 & \underline{24.70} & 0.3281 & 33.32 & 0.0769 & 28.38 & 0.2473 & 25.40 & 0.4232 & 33.54 & 0.0442 & 28.87 & 0.1179 & \underline{25.38} & 0.2219 \\
DPIR & \textbf{33.42} & 0.0540 & \textbf{27.98} & 0.1935 & 24.63 & 0.3542 & \underline{33.61} & 0.0637 & 28.42 & 0.2482 & 25.42 & 0.4286 & \textbf{34.22} & 0.0385 & \underline{29.06} & 0.1246 & 25.05 & 0.2497 \\
DiffPIR & 32.05 & 0.0462 & 27.32 & 0.1773 & 24.50 & 0.3131 & 32.04 & 0.0626 & 27.65 & 0.2271 & 25.17 & 0.3795 & 33.16 & \textbf{0.0296} & 28.72 & 0.1115 & \textbf{25.67} & 0.2097 \\
\midrule
RAM2$^\ast$ & 33.42 & 0.0412 & 28.54 & 0.1451 & 25.43 & 0.2595 & 33.58 & 0.0574 & 28.78 & 0.1877 & 25.92 & 0.3154 & 34.07 & 0.0304 & 29.77 & 0.0859 & 26.56 & 0.1602 \\
\midrule
\multicolumn{19}{l}{\textit{Inpainting and super-resolution}} \\
  & \multicolumn{2}{c}{Inpaint.} & \multicolumn{2}{c}{SR $\times2$} & \multicolumn{2}{c}{SR $\times4$} & \multicolumn{2}{c}{Inpaint.} & \multicolumn{2}{c}{SR $\times2$} & \multicolumn{2}{c}{SR $\times4$} & \multicolumn{2}{c}{Inpaint.} & \multicolumn{2}{c}{SR $\times2$} & \multicolumn{2}{c}{SR $\times4$} \\
\cmidrule(lr){2-3} \cmidrule(lr){4-5} \cmidrule(lr){6-7} \cmidrule(lr){8-9} \cmidrule(lr){10-11} \cmidrule(lr){12-13} \cmidrule(lr){14-15} \cmidrule(lr){16-17} \cmidrule(lr){18-19}
Model & PSNR & LPIPS & PSNR & LPIPS & PSNR & LPIPS & PSNR & LPIPS & PSNR & LPIPS & PSNR & LPIPS & PSNR & LPIPS & PSNR & LPIPS & PSNR & LPIPS \\
\midrule
TDV$\times3$ & \underline{28.31} & \underline{0.1003} & 23.79 & 0.4678 & 21.28 & 0.6472 & \textbf{29.15} & 0.1284 & 25.16 & 0.5008 & 22.66 & 0.6754 & \underline{30.07} & \underline{0.0604} & 23.05 & 0.4800 & 20.21 & 0.6270 \\
TDV$\times4$ & \textbf{28.36} & \textbf{0.0976} & 23.80 & 0.4708 & \underline{21.34} & 0.6412 & \textbf{29.15} & \underline{0.1276} & 25.19 & 0.5147 & 22.70 & 0.6560 & \textbf{30.17} & \textbf{0.0581} & 23.22 & 0.4471 & \underline{20.34} & 0.5827 \\
GS-TDV$\times3$ & 27.97 & 0.1048 & 23.95 & 0.4211 & 21.31 & \underline{0.6013} & 28.85 & 0.1317 & \underline{25.37} & 0.4703 & \underline{22.79} & \textbf{0.6450} & 29.60 & 0.0649 & 23.36 & 0.3651 & 20.14 & 0.6063 \\
GS-TDV$\times4$ & 27.78 & 0.1031 & \textbf{24.00} & \underline{0.4139} & \underline{21.34} & 0.6227 & \underline{28.89} & \textbf{0.1268} & \textbf{25.41} & \underline{0.4624} & \textbf{22.81} & 0.6607 & 29.72 & 0.0619 & 23.44 & 0.3548 & 20.15 & 0.6144 \\
RAM & 27.67 & 0.1526 & 23.36 & 0.4499 & 19.74 & 0.8827 & 28.51 & 0.1717 & 24.77 & 0.4816 & 20.72 & 0.8871 & 28.53 & 0.1069 & 22.67 & 0.3918 & 18.58 & 0.9010 \\
GSPnP & 27.50 & 0.1915 & \underline{23.98} & \textbf{0.3983} & \textbf{21.42} & \textbf{0.5849} & 28.46 & 0.2077 & 25.31 & \textbf{0.4539} & 22.78 & \underline{0.6488} & 28.48 & 0.1222 & \textbf{23.53} & \textbf{0.3317} & \textbf{20.36} & \textbf{0.5613} \\
DPIR & 28.04 & 0.1265 & 23.74 & 0.4398 & 21.03 & 0.6523 & 28.71 & 0.1519 & 25.07 & 0.4967 & 22.33 & 0.7111 & 29.02 & 0.0847 & 22.97 & 0.3862 & 19.74 & 0.6510 \\
DiffPIR & 27.54 & 0.1048 & 23.55 & 0.4545 & 20.86 & 0.6419 & 27.92 & 0.1384 & 25.05 & 0.4732 & 22.64 & 0.6590 & 29.68 & 0.0653 & \underline{23.51} & \underline{0.3405} & 20.31 & \underline{0.5628} \\
\midrule
RAM2$^\ast$ & 29.01 & 0.0979 & 24.74 & 0.3173 & 21.86 & 0.4809 & 29.44 & 0.1213 & 25.77 & 0.3939 & 23.13 & 0.5617 & 30.74 & 0.0620 & 24.72 & 0.2247 & 21.18 & 0.3928 \\
\bottomrule
\end{tabular}%
}
$^\ast$No training details of RAM2 are available, so model could have been partially trained on these test sets .
\end{table*}

\begin{table*}[ht]
\centering
\caption{Grayscale results for Gaussian deblurring, motion deblurring, and inpainting / super-resolution (Mean PSNR in dB and LPIPS). Best values are \textbf{bolded} and second-best are \underline{underlined}.}
\label{tab:gray_all}
\small
\setlength{\tabcolsep}{3pt}
\resizebox{.7\textwidth}{!}{%
\begin{tabular}{l|cccccc|cccccc}
\toprule
 & \multicolumn{6}{c}{BSD68} & \multicolumn{6}{c}{Urban100} \\
\cmidrule(lr){2-7} \cmidrule(lr){8-13}
\midrule
\multicolumn{13}{l}{\textit{Gaussian deblurring}} \\
 & \multicolumn{2}{c}{Easy} & \multicolumn{2}{c}{Medium} & \multicolumn{2}{c}{Hard} & \multicolumn{2}{c}{Easy} & \multicolumn{2}{c}{Medium} & \multicolumn{2}{c}{Hard} \\
\cmidrule(lr){2-3} \cmidrule(lr){4-5} \cmidrule(lr){6-7} \cmidrule(lr){8-9} \cmidrule(lr){10-11} \cmidrule(lr){12-13}
Model & PSNR & LPIPS & PSNR & LPIPS & PSNR & LPIPS & PSNR & LPIPS & PSNR & LPIPS & PSNR & LPIPS \\
\midrule
TDVx3 & 31.47 & 0.1190 & 25.32 & 0.4956 & 22.85 & 0.7054 & 31.06 & 0.0731 & 23.64 & 0.4077 & 20.58 & 0.6133 \\
TDVx4 & 31.26 & 0.1312 & 25.27 & 0.5017 & 22.83 & 0.7014 & 31.01 & 0.0773 & 23.67 & 0.4038 & \textbf{20.61} & 0.6232 \\
GSTDVx3 & \textbf{31.91} & \textbf{0.0887} & 25.51 & 0.4453 & \textbf{22.94} & 0.6632 & \underline{31.79} & 0.0599 & 23.90 & \underline{0.3403} & 20.59 & \underline{0.5585} \\
GSTDVx4 & \underline{31.89} & \underline{0.0889} & \underline{25.53} & \underline{0.4433} & \underline{22.90} & 0.6929 & \textbf{31.97} & \textbf{0.0529} & \textbf{23.98} & 0.3465 & \underline{20.60} & 0.5931 \\
RAM & 31.51 & 0.1264 & \textbf{25.59} & \textbf{0.4187} & \textbf{22.94} & \textbf{0.6281} & 30.92 & 0.0752 & \underline{23.97} & \textbf{0.2882} & 20.59 & \textbf{0.5088} \\
GSPnP & 30.65 & 0.1718 & 25.34 & 0.4710 & 22.79 & 0.7077 & 31.70 & 0.0699 & \textbf{23.98} & 0.3536 & 20.56 & 0.6016 \\
DPIR & 31.52 & 0.1563 & 25.44 & 0.4811 & 22.83 & 0.6971 & 31.54 & 0.0848 & 23.81 & 0.3615 & 20.48 & 0.6082 \\
DiffPIR & 31.16 & 0.1017 & 25.18 & 0.4493 & 22.65 & \underline{0.6626} & 31.40 & \underline{0.0567} & 23.79 & 0.3420 & 20.51 & 0.5730 \\
\midrule
RAM2$^\ast$ & 32.18 & 0.0933 & 25.87 & 0.3841 & 23.18 & 0.5836 & 32.56 & 0.0546 & 25.08 & 0.2320 & 21.43 & 0.4002 \\
\midrule
\multicolumn{13}{l}{\textit{Motion deblurring}} \\
 & \multicolumn{2}{c}{Easy} & \multicolumn{2}{c}{Medium} & \multicolumn{2}{c}{Hard} & \multicolumn{2}{c}{Easy} & \multicolumn{2}{c}{Medium} & \multicolumn{2}{c}{Hard} \\
\cmidrule(lr){2-3} \cmidrule(lr){4-5} \cmidrule(lr){6-7} \cmidrule(lr){8-9} \cmidrule(lr){10-11} \cmidrule(lr){12-13}
Model & PSNR & LPIPS & PSNR & LPIPS & PSNR & LPIPS & PSNR & LPIPS & PSNR & LPIPS & PSNR & LPIPS \\
\midrule
TDVx3 & 31.51 & 0.1042 & 26.87 & 0.3297 & 24.27 & 0.5362 & 32.73 & \underline{0.0581} & 27.21 & 0.2053 & 23.81 & 0.3499 \\
TDVx4 & 31.51 & 0.1091 & 26.87 & 0.3321 & 24.25 & 0.5373 & 32.85 & \underline{0.0581} & 27.35 & 0.2086 & 24.01 & 0.3493 \\
GSTDVx3 & 31.74 & 0.1004 & \underline{27.03} & 0.2747 & \underline{24.39} & 0.4278 & 32.87 & 0.0622 & 27.64 & 0.1545 & 23.79 & 0.2819 \\
GSTDVx4 & \underline{31.76} & \underline{0.0990} & \textbf{27.07} & \underline{0.2697} & \textbf{24.43} & \underline{0.4258} & \underline{33.03} & 0.0609 & \underline{27.85} & \textbf{0.1409} & 23.86 & 0.2811 \\
RAM & 31.07 & 0.1420 & 26.89 & \textbf{0.2538} & \underline{24.39} & \textbf{0.4093} & 31.03 & 0.0811 & 26.95 & \underline{0.1540} & 23.84 & \textbf{0.2623} \\
GSPnP & 31.31 & 0.1169 & 26.69 & 0.2939 & 24.12 & 0.4418 & 32.52 & 0.0727 & 27.46 & 0.1699 & 23.52 & 0.3468 \\
DPIR & \textbf{31.77} & 0.1232 & 26.99 & 0.3351 & 24.35 & 0.5188 & \textbf{33.20} & 0.0658 & \textbf{27.94} & 0.1735 & \underline{24.13} & 0.3173 \\
DiffPIR & 30.71 & \textbf{0.0830} & 26.41 & 0.2856 & 24.17 & 0.4663 & 32.42 & \textbf{0.0442} & 27.55 & 0.1588 & \textbf{24.46} & \underline{0.2700} \\
\midrule
RAM2$^\ast$ & 31.82 & 0.0980 & 27.29 & 0.2578 & 24.72 & 0.4078 & 33.00 & 0.0556 & 28.45 & 0.1311 & 25.19 & 0.2173 \\
\midrule
\multicolumn{13}{l}{\textit{Inpainting and super-resolution}} \\
 & \multicolumn{2}{c}{Inpaint.} & \multicolumn{2}{c}{SR $\times2$} & \multicolumn{2}{c}{SR $\times4$} & \multicolumn{2}{c}{Inpaint.} & \multicolumn{2}{c}{SR $\times2$} & \multicolumn{2}{c}{SR $\times4$} \\
\cmidrule(lr){2-3} \cmidrule(lr){4-5} \cmidrule(lr){6-7} \cmidrule(lr){8-9} \cmidrule(lr){10-11} \cmidrule(lr){12-13}
Model & PSNR & LPIPS & PSNR & LPIPS & PSNR & LPIPS & PSNR & LPIPS & PSNR & LPIPS & PSNR & LPIPS \\
\midrule
TDVx3 & \textbf{28.30} & 0.1796 & 24.62 & 0.5648 & 22.34 & 0.7405 & \underline{29.80} & 0.0895 & 22.85 & 0.4414 & \underline{19.94} & 0.6672 \\
TDVx4 & \underline{28.29} & \textbf{0.1517} & 24.55 & 0.5744 & 22.31 & 0.7347 & \textbf{29.98} & \underline{0.0850} & 22.84 & 0.4425 & 19.90 & 0.6885 \\
GSTDVx3 & 28.02 & 0.1847 & \underline{24.76} & \underline{0.5089} & \textbf{22.41} & \underline{0.6988} & 29.34 & 0.0934 & 22.91 & \underline{0.3975} & 19.88 & \textbf{0.6091} \\
GSTDVx4 & 28.03 & 0.1855 & \textbf{24.78} & 0.5142 & 22.34 & 0.7330 & 29.54 & 0.0934 & \textbf{23.02} & 0.4026 & 19.88 & 0.6700 \\
RAM & 27.76 & 0.2234 & 24.53 & 0.5102 & 21.53 & 0.7641 & 28.28 & 0.1329 & 22.52 & 0.4294 & 19.10 & 0.7564 \\
GSPnP & 27.39 & 0.2207 & 24.75 & 0.5172 & \underline{22.39} & 0.7077 & 28.55 & 0.1360 & \underline{23.01} & 0.4097 & \textbf{19.95} & 0.6531 \\
DPIR & 27.77 & 0.1796 & 24.57 & 0.5459 & 22.08 & 0.7529 & 29.21 & 0.1008 & 22.81 & 0.4176 & 19.70 & 0.6796 \\
DiffPIR & 27.28 & \underline{0.1664} & 24.43 & \textbf{0.5067} & 22.15 & \textbf{0.6969} & 29.22 & \textbf{0.0806} & 22.89 & \textbf{0.3974} & 19.86 & \underline{0.6189} \\
\midrule
RAM2$^\ast$ & 28.52 & 0.1709 & 25.08 & 0.4500 & 22.62 & 0.6275 & 30.21 & 0.0860 & 24.09 & 0.2683 & 20.78 & 0.4480 \\
\bottomrule
\end{tabular}%
}

{\scriptsize $^\ast$No training details of RAM2 are available, so model could have been partially trained on these test sets.}
\end{table*}

\begin{table*}[ht]
\centering
\caption{Reconstruction runtime for the grayscale results (mean $\pm$ standard deviation in seconds per image) on \textbf{BSD68} ($\approx 481 \times 321$) and \textbf{Urban} ($\approx 1024 \times 1024$). All methods were run on a single NVIDIA A100 GPU.}
\label{tab:runtime_cbsd68}
\small
\setlength{\tabcolsep}{4pt}
\resizebox{\textwidth}{!}{%
\begin{tabular}{l|cccc|cccc}
\toprule
 & \multicolumn{4}{c}{BSD68} & \multicolumn{4}{c}{Urban100} \\
\cmidrule(lr){2-5} \cmidrule(lr){6-9}
Model & Gaussian (med.) & Motion (med.) & Inpaint. & SR $\times2$ & Gaussian (med.) & Motion (med.) & Inpaint. & SR $\times2$ \\
\midrule
TDV$\times3$ & $2.99{\scriptstyle \pm 1.13}$ & $2.29{\scriptstyle \pm 0.38}$ & $4.14{\scriptstyle \pm 2.71}$ & $5.37{\scriptstyle \pm 2.36}$ & $14.65{\scriptstyle \pm 4.44}$ & $14.17{\scriptstyle \pm 4.16}$ & $19.27{\scriptstyle \pm 11.46}$ & $25.18{\scriptstyle \pm 11.21}$ \\
TDV$\times4$ & $3.39{\scriptstyle \pm 1.16}$ & $2.77{\scriptstyle \pm 0.46}$ & $3.42{\scriptstyle \pm 1.62}$ & $4.29{\scriptstyle \pm 1.40}$ & $25.71{\scriptstyle \pm 8.29}$ & $18.04{\scriptstyle \pm 7.02}$ & $21.36{\scriptstyle \pm 10.44}$ & $63.72{\scriptstyle \pm 44.73}$ \\
GS-TDV$\times3$ & $0.42{\scriptstyle \pm 0.44}$ & $0.25{\scriptstyle \pm 0.06}$ & $1.01{\scriptstyle \pm 0.55}$ & $0.47{\scriptstyle \pm 0.21}$ & $2.00{\scriptstyle \pm 0.71}$ & $1.64{\scriptstyle \pm 1.18}$ & $6.00{\scriptstyle \pm 3.11}$ & $2.92{\scriptstyle \pm 1.05}$ \\
GS-TDV$\times4$ & $0.37{\scriptstyle \pm 0.14}$ & $0.27{\scriptstyle \pm 0.05}$ & $1.32{\scriptstyle \pm 0.69}$ & $0.47{\scriptstyle \pm 0.13}$ & $5.06{\scriptstyle \pm 14.40}$ & $1.81{\scriptstyle \pm 1.15}$ & $6.50{\scriptstyle \pm 3.58}$ & $4.01{\scriptstyle \pm 2.31}$ \\
RAM & $0.09{\scriptstyle \pm 0.01}$ & $0.10{\scriptstyle \pm 0.00}$ & $0.07{\scriptstyle \pm 0.01}$ & $0.11{\scriptstyle \pm 0.00}$ & $0.55{\scriptstyle \pm 0.08}$ & $0.55{\scriptstyle \pm 0.08}$ & $0.56{\scriptstyle \pm 0.10}$ & $0.61{\scriptstyle \pm 0.09}$ \\
GSPnP & $1.44{\scriptstyle \pm 0.28}$ & $3.20{\scriptstyle \pm 0.90}$ & $4.75{\scriptstyle \pm 2.17}$ & $0.59{\scriptstyle \pm 0.32}$ & $8.63{\scriptstyle \pm 3.37}$ & $12.74{\scriptstyle \pm 5.14}$ & $48.19{\scriptstyle \pm 29.52}$ & $13.11{\scriptstyle \pm 6.17}$ \\
DPIR & $0.28{\scriptstyle \pm 0.01}$ & $0.28{\scriptstyle \pm 0.01}$ & $0.29{\scriptstyle \pm 0.01}$ & $0.20{\scriptstyle \pm 0.00}$ & $3.49{\scriptstyle \pm 0.65}$ & $3.51{\scriptstyle \pm 0.67}$ & $3.52{\scriptstyle \pm 0.67}$ & $3.52{\scriptstyle \pm 0.67}$ \\
DiffPIR & $30.48{\scriptstyle \pm 0.22}$ & $28.23{\scriptstyle \pm 0.21}$ & $28.18{\scriptstyle \pm 0.21}$ & $24.22{\scriptstyle \pm 0.24}$ & $165.77{\scriptstyle \pm 16.70}$ & $165.68{\scriptstyle \pm 16.69}$ & $165.48{\scriptstyle \pm 16.67}$ & $165.66{\scriptstyle \pm 16.68}$ \\ \midrule
RAM2$^\ast$ & $0.23{\scriptstyle \pm 0.02}$ & $0.22{\scriptstyle \pm 0.00}$ & $0.21{\scriptstyle \pm 0.01}$ & $0.21{\scriptstyle \pm 0.00}$ & $0.70{\scriptstyle \pm 0.10}$ & $0.72{\scriptstyle \pm 0.11}$ & $0.69{\scriptstyle \pm 0.10}$ & $0.72{\scriptstyle \pm 0.10}$ \\
\bottomrule
\end{tabular}%
}
\end{table*}

\end{document}